\documentclass[twoside]{article}

\usepackage[accepted]{aistats2027}
\usepackage{booktabs}
\usepackage[table]{xcolor}
\usepackage{natbib}
\usepackage{colortbl}
\usepackage{makecell}
\newcolumntype{C}[1]{>{\columncolor{#1}}c}

\usepackage{listings}

\usepackage{fancyvrb}
\usepackage{fvextra} 

\DefineVerbatimEnvironment{PromptBlock}{Verbatim}{
  fontsize=\footnotesize,
  breaklines=true,
  breakanywhere=true,
  breaksymbolleft=,
  breaksymbolright=,
  xleftmargin=1em,
  frame=single,
  rulecolor=\color{black!20}
}

\definecolor{darkgray}{RGB}{64, 64, 64}
\definecolor{darkgreen}{rgb}{0.0, 0.5, 0.0}
\definecolor{darkred}{rgb}{0.7, 0.0, 0.0}
\definecolor{lightblue}{RGB}{220, 230, 241}
\definecolor{lightgray}{RGB}{245, 245, 245}
\definecolor{lightgreen}{RGB}{217, 234, 211}
\definecolor{lightyellow}{RGB}{255, 242, 204}
\usepackage{amsmath,amssymb,amsthm}
\usepackage{algorithm}
\usepackage{algorithmic}
\usepackage{graphicx}
\usepackage{multirow}
\usepackage[most]{tcolorbox}

\newtheoremstyle{icmltheorem}
  {3pt}{3pt}{\itshape}{}{\bfseries}{.}{.5em}{}
\theoremstyle{icmltheorem}

\newtheoremstyle{icmldefinition}
  {3pt}{3pt}{\normalfont}{}{\bfseries}{.}{.5em}{}
\theoremstyle{icmldefinition}

\newcommand{\KL}{\mathrm{KL}}

\begin{document}

%

%

\twocolumn[

\aistatstitle{Foundation-
Oriented Cognitive Adaptation Learning}

\aistatsauthor{
Nitin Vetcha$^{1}$ \And
Ashwin K M$^{2}$ \And
Kai Wang$^{3}$ \And
Dianbo Liu$^{1}$
}

\vspace{0.1cm}
\aistatsaddress{
$^{1}$ National University of Singapore $^{2}$ Indian Institute of Science $^{3}$ Tencent
}
]

\begin{abstract}
  Adapting large language models (LLMs) to specialized domains remains challenging because existing methods, particularly bi-level meta-learning, couple generalization and adaptation objectives into a single nested optimization. We identify that this coupling induces severe gradient interference under heterogeneous task distributions, forcing models into ``compromise" solutions that fail to specialize. To resolve this structural bottleneck, we propose \textbf{FOCAL} (\textbf{F}oundation-\textbf{O}riented \textbf{C}ognitive \textbf{A}daptation \textbf{L}earning), a paradigm that algorithmically unrolls the optimization loop into three temporally independent stages. Rather than optimizing conflicting objectives simultaneously, FOCAL imposes a strict hierarchy: (1) Foundation Consolidation first stabilizes cross-task knowledge using a hyper-convolutional generator; (2) Knowledge-Task Alignment explicitly maps this foundation to target semantics via a variational bottleneck; and (3) Refinement performs lightweight specialization. This temporal unrolling eliminates the ``tug-of-war" between conflicting task gradients observed in standard meta-learning. Empirical results on language models show that FOCAL outperforms bi-level baselines (e.g. MAML-en-LLM) on in-domain tasks and achieves strong out-of-domain generalization. Crucially, analysis reveals that FOCAL generates 6.5$\times$ sparser, highly distinct adaptation signatures for different domains, validating that unrolling the optimization loop is a necessary condition for robust, task-specific adaptation. 
\end{abstract}

\section{Introduction}
\label{sec:intro}
The remarkable success of large language models (LLMs) \citep{achiam2023gpt,yang2024qwen2,dubey2024llama} has established them as powerful general-purpose systems \citep{wei2022emergent,radford2019language}, exhibiting strong zero-shot and transfer performance across a wide range of natural language tasks \citep{kojima2022large,brown2020language,dong2024survey}. However, when deployed in specialized domains such as mathematics, medicine, law, or programming, these models frequently exhibit systematic deficiencies in domain-specific knowledge, reasoning structure and terminological precision \citep{yue2025benchmarking,hager2024evaluation,fei2024lawbench,dinh2023large,chen2024deep}. As a result, domain adaptation has emerged as a central challenge: specializing pretrained models to target task distributions while preserving their general capabilities.

Current approaches to adaptation primarily rely on bi-level learning paradigms, such as Model-Agnostic Meta-Learning (MAML) \citep{finn2017model} and its LLM-specialized formulations \citep{sinha2024maml,zhang2025amortizedbayesianmetalearninglowrank}. These methods formulate adaptation as a nested optimization problem, aiming to learn an initialization that is highly responsive to task-specific gradients. \textbf{However, we identify a fundamental structural weakness in this formulation:} by coupling cross-task generalization (outer loop) and task-specific adaptation (inner loop) into a single joint objective, these methods force shared parameters to simultaneously satisfy conflicting requirements. Under heterogeneous task distributions, this coupling induces severe \textbf{gradient interference}, where gradients from semantically distinct tasks cancel each other out. This ``tug-of-war'' effectively traps the model in a ``compromise'' solution, a barycenter that minimizes average loss but fails to capture the distinct geometric structure required for any single specialized domain, a phenomenon consistent with theoretical findings on the variance and overfitting risks of bilevel objectives \citep{chen2022benign}.

\begin{table*}[t]
\caption{\textbf{Claim $\rightarrow$ Evidence Map: Core Contributions and Supporting Evidence
}}
\label{tab:claim_evidence}
\centering
\scriptsize
\setlength{\tabcolsep}{3pt}
\begin{tabular}{p{0.21\linewidth} p{0.43\linewidth} p{0.14\linewidth} p{0.19\linewidth}}
\rowcolor{darkgray}
\textbf{\textcolor{white}{Claim}} & \textbf{\textcolor{white}{Evidence \& Location}} & \textbf{\textcolor{white}{Metric/Analysis}} & \textbf{\textcolor{white}{Fails When / When not}} \\
\midrule
\rowcolor{lightgray}
\textbf{C1:} Coupled bi-level optimization yields gradient conflict, forcing compromise LoRA patterns (``barcode'' effect). &
\textbf{Gradient Analysis:} MAML-en-LLM shows high gradient cosine similarity (mean=0.884, std=0.047) vs. FOCAL (mean=0.749, std=0.116) indicating undifferentiated updates. See \textbf{§\ref{sec:gradient_analysis}}, Fig.~\ref{fig:gradient_conflict_main}, Table~\ref{tab:gradient_conflict_main}. \textbf{Visual Evidence:} LoRA weight patterns overlap across tasks. See Fig.~\ref{fig:lora_patterns_main}. &
Pairwise gradient $\cos(g_i,g_j)$; LoRA pattern overlap &
Task distribution has low diversity or single domain \\
\midrule
\textbf{C2:} Temporal stage separation enables task-specific adaptation signatures with 6.5$\times$ higher sparsity. &
\textbf{Sparsity Analysis:} FOCAL exhibits 10.01\% sparsity vs. MAML-en-LLM 1.55\% (6.5$\times$ higher), with 65\% lower L1 norm but 1.8$\times$ higher max weights. See \textbf{§\ref{sec:weight_analysis}}, Table~\ref{tab:lora_weight_main}. \textbf{Signature Visualization:} Distinct per-domain patterns (Code vs. Medical vs. Math). See \textbf{§\ref{sec:visual_analysis}}, Fig.~\ref{fig:lora_patterns_main}, Fig.~\ref{fig:lora_heatmap_appendix}. &
Weight sparsity (\%); $\|W\|_1, \|W\|_2$; visual separation &
Tasks require dense parameter rewiring (e.g., language switching) \\
\midrule
\rowcolor{lightgray}
\textbf{C3:} Alignment + Refinement stages essential for OOD generalization; Consolidation alone can degrade OOD performance. &
\textbf{Ablation Evidence:} Stage 1 only shows -37.1\% on GSM-8K (OOD) for 1.5B model; full pipeline recovers to +57.7\%. Stage 2+3 critical for semantic alignment to distant domains. See \textbf{§4.3 (Ablation Studies)}, Table~\ref{tab:ablation_studies}, Fig.~\ref{fig:Ablation}. &
$\Delta$ accuracy on OOD benchmarks (GSM-8K, MATH, JAMA) &
OOD tasks already well-aligned with source distribution \\
\midrule
\textbf{C4:} FOCAL outperforms bi-level baselines (MAML-en-LLM, ABMLL) on in-domain and OOD tasks across two model scales. &
\textbf{Performance Results:} Qwen2.5-1.5B: +2.2 pts (in-domain), +5.2 pts (OOD) vs. MAML; +5.3 pts (in-domain), +13.2 pts (OOD) vs. ABMLL. Qwen2.5-0.5B: +6.5 pts, +1.6 pts vs. MAML-en-LLM. See \textbf{§\ref{sec:experiments}}, Table~\ref{tab:focal_results}. &
Average accuracy across 6 in-domain + 6 OOD benchmarks &
Small models ($<$2B params) with limited capacity \\
\midrule
\rowcolor{lightgray}
\textbf{C5:} Computational cost: Foundation consolidation is one-time; per-task overhead is lightweight bounded inference. &
\textbf{Complexity Analysis:} Stage 1 amortized across all tasks. Stages 2+3 require single VAE forward pass + bounded RL strategy selection (vs. bi-level inner-loop optimization or self-evolution rollouts). See \textbf{§2.6 (Computational Characteristics)}, Appendix~\ref{sec:computational_analysis}. &
Training steps, wall-clock time &
Frequent task distribution shifts requiring re-consolidation \\
\bottomrule
\end{tabular}
\vspace{-0.8em}
\end{table*}

To resolve this optimization bottleneck, we propose \textbf{FOCAL} (Foundation-Oriented Cognitive Adaptation Learning), a paradigm that \textbf{algorithmically unrolls the optimization loop into three temporally independent stages.} We hypothesize that generalization and specialization are conflicting objectives that must be optimized sequentially rather than simultaneously. FOCAL imposes a strict temporal hierarchy to decouple these pressures:
(1) \textbf{Foundation Consolidation} stabilizes cross-task knowledge using a hyper-convolutional parameter generator, shielded from target-specific gradient noise;
(2) \textbf{Knowledge-Task Alignment} explicitly maps this foundation to the target task’s semantic manifold via a variational bottleneck; and
(3) \textbf{Task-Specific Refinement} performs lightweight specialization on these pre-aligned parameters.

By algorithmically unrolling the adaptation objective, FOCAL eliminates the structural conflict inherent in bi-level optimization. The benefits of this decoupling are empirically evident: while bi-level baselines produce dense, overlapping weight updates across diverse tasks (``barcodes''), FOCAL generates \textbf{sparse, highly distinct adaptation signatures} for different domains. Across benchmarks in mathematics, coding and medicine using language models, FOCAL outperforms bi-level meta-learning methods by substantial margins, validating that temporal separation is a necessary condition for robust specialization.

\paragraph{Contributions.} This paper makes the following contributions:
\begin{itemize}
    \item We identify \textbf{gradient interference} in coupled bi-level optimization as the primary structural bottleneck preventing robust LLM adaptation in heterogeneous domains.
    \item We introduce \textbf{FOCAL}, a paradigm that \textbf{algorithmically unrolls the adaptation loop} into temporally separated stages (Consolidation, Alignment, Refinement), effectively orthogonalizing the generalization and specialization objectives.
    \item We demonstrate through extensive empirical analysis that FOCAL produces \textbf{6.5$\times$ sparser and structurally distinct} adaptation signatures, achieving state-of-the-art transfer performance on both in-domain and out-of-domain benchmarks.
\end{itemize}

\begin{figure*}
    \centering
    \includegraphics[width=\linewidth]{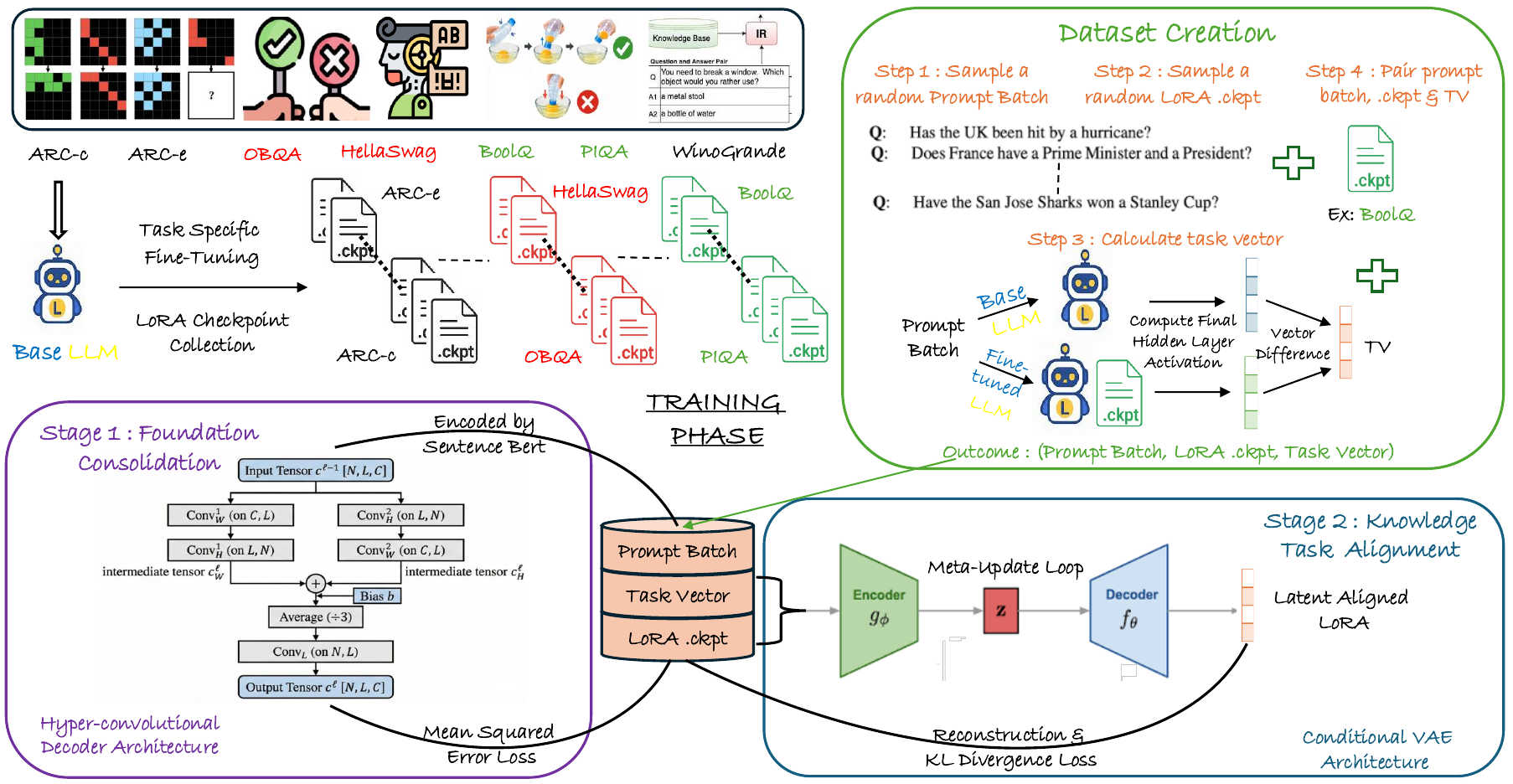}
    \caption{Training Phase of FOCAL
    }
    \label{fig:FOCAL_TP}
\end{figure*}

\noindent The remainder of this paper is organized as follows: Section~\ref{sec:methodology} presents the FOCAL framework, detailing the three-stage architecture, Section~\ref{sec:behavioral_analysis} provides behavioral analysis validating that temporal separation eliminates gradient interference and enables task-specific adaptation through gradient conflict analysis, LoRA weight sparsity measurements and visual evidence of distinct adaptation signatures. Section~\ref{sec:experiments} presents experimental results comparing FOCAL against bi-level meta-learning baselines across in-domain and out-of-domain benchmarks, followed by ablation studies that decompose the contributions of each stage. Section~\ref{sec:conclusion} concludes with a discussion of findings and limitations. Additional implementation details, cognitive foundations motivating temporal separation, related work, computational complexity analysis and extended experimental results are provided in the appendices.

\section{Methodology}
\label{sec:methodology}

\subsection{Preliminaries and Problem Setting}

Let $\mathcal{X}$ and $\mathcal{Y}$ denote input and output spaces. A task $\mathcal{T}$ is defined by a data distribution $p_{\mathcal{T}}(x,y)$ and a loss function $\ell:\mathcal{Y}\times\mathcal{Y}\rightarrow\mathbb{R}_+$. We assume access to a distribution of training tasks $p(\mathcal{T})$. We consider a pretrained large language model with frozen parameters $\theta_0$. Adaptation is performed using low-rank adapters (LoRA), parameterized as
\begin{equation}
W = W_0 + BA^\top, \quad A \in \mathbb{R}^{r \times d_{\text{in}}}, \quad B \in \mathbb{R}^{d_{\text{out}} \times r},
\end{equation}
where $r \ll \min(d_{\text{in}}, d_{\text{out}})$. All adapter parameters are collected into a vector $\theta^a \in \mathbb{R}^D$. Given a previously unseen task $\mathcal{T}_*$, the objective is to obtain task-adapted parameters $\theta^a_{\mathcal{T}_*}$ using information from $p(\mathcal{T})$ and task-specific context. Bi-level meta-learning methods formulate adaptation via nested optimization,
\begin{align}
\theta^* &= \arg\min_\theta \mathbb{E}_{\mathcal{T}\sim p(\mathcal{T})}
\left[ \mathcal{L}_{\mathcal{T}}(\theta'_{\mathcal{T}}) \right], \\
\text{where } \theta'_{\mathcal{T}} &= \theta - \eta \nabla_\theta \mathcal{L}_{\mathcal{T}}(\theta),
\end{align}
as in MAML-style approaches \citep{finn2017model,sinha2024maml,zhang2025amortizedbayesianmetalearninglowrank}. Self-play methods instead generate task supervision autonomously and optimize via self-rewarding objectives \citep{fang2025serl}. FOCAL adopts a different formulation by decomposing adaptation into temporally ordered stages.

\begin{figure}
    \centering
    \includegraphics[width=\linewidth]{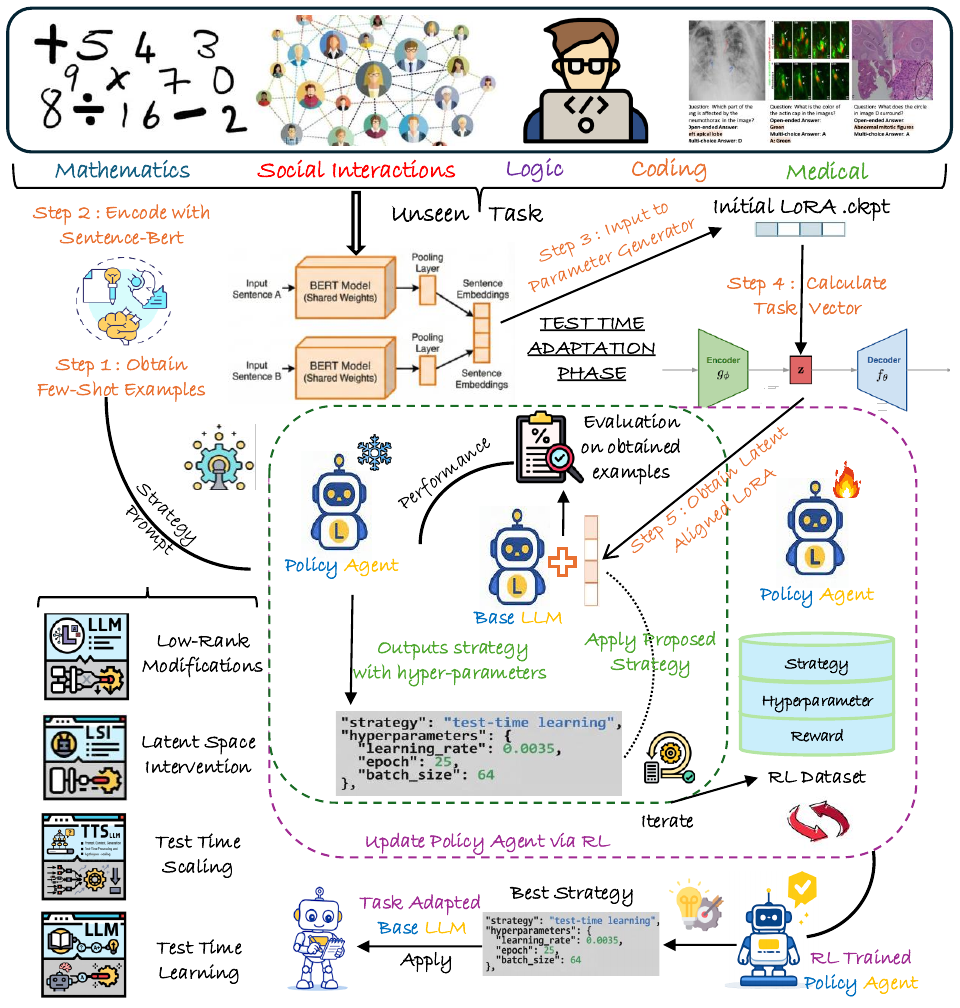}
    \caption{Test Time Adaptation Phase of FOCAL
    }
    \label{fig:FOCAL_TTA}
\end{figure}

\subsection{Overview of FOCAL}

FOCAL (Foundation-Oriented Cognitive Adaptation Learning) resolves the bi-level optimization conflict through a principled algorithmic intervention: \textbf{temporal unrolling}. Rather than simultaneously optimizing coupled objectives that induce gradient interference, FOCAL decomposes the adaptation process into three strictly ordered stages that operate on distinct optimization manifolds:
\begin{enumerate}
    \item[(i)] \emph{Foundation Consolidation} learns a mapping from task context to effective adapter parameters across the training task distribution, operating in isolation from target-specific gradients;
    \item[(ii)] \emph{Knowledge-Task Alignment} explicitly aligns consolidated parameters with target task semantics via a variational bottleneck, ensuring representational compatibility before any specialization occurs; and
    \item[(iii)] \emph{Task-Specific Refinement} performs lightweight specialization using inference-time optimization strategies.
\end{enumerate}
Crucially, each stage is optimized independently and applied in sequence-no stage sees gradients from another. This strict temporal separation is not incidental engineering but the \textit{algorithmic mechanism} that decouples conflicting objectives. As we demonstrate in Section~\ref{sec:behavioral_analysis}, this structural choice produces qualitatively different optimization dynamics: sparse, task-specific adaptation signatures rather than the diffuse ``compromise'' patterns characteristic of coupled approaches.

\subsection{Stage I: Foundation Consolidation}

Foundation Consolidation learns a prompt-conditioned parameter generator $\mathcal{G}_\phi$ that maps task context directly to LoRA adapter parameters, isolating cross-task knowledge from target-specific gradients. Given a task $\mathcal{T}$, representative prompts $\{p_1,\ldots,p_N\}$ are encoded via a frozen text encoder into a conditioning tensor $\mathbf{C} \in \mathbb{R}^{B \times N \times L \times C}$. A hyper-convolutional decoder transforms $\mathbf{C}$ into tokenized LoRA parameters through cascaded convolutional blocks with horizontal, vertical and layer-wise convolutions. LoRA parameters are tokenized by layer index, normalized and augmented with 2D positional embeddings following prior work~\citep{wang2025recurrent,liang2025draganddropllmszeroshotprompttoweights}. Full details are provided in Appendix~\ref{sec:appendix_ckpt_collection}. The generator is trained via supervised regression on paired prompt batches and task-specific LoRA checkpoints:
\begin{equation}
\phi^* = \arg\min_\phi
\mathbb{E}_{\mathcal{T}\sim p(\mathcal{T})}
\left[
\left\|
\theta^a_{\text{gen}}(\phi;\mathcal{C}_{\mathcal{T}})
-
\theta^a_{\text{gt}}
\right\|^2
\right].
\label{eq:focal_consolidation}
\end{equation}

\subsection{Stage II: Knowledge-Task Alignment}

Generated parameters may be misaligned with target task semantics, particularly under domain shift. FOCAL performs explicit alignment using a task-aware conditional Variational Autoencoder (VAE). Following task-vector formulations \citep{ilharco2022editing}, we define
$
\mathbf{v}_{\mathcal{T}_*} = \mathbf{z}^{\text{ft}}_{\mathcal{T}_*} - \mathbf{z}^{(0)},
$
where $\mathbf{z}^{(0)}$ and $\mathbf{z}^{\text{ft}}_{\mathcal{T}_*}$ denote last-layer representations of the pretrained and task-adapted models, respectively. Given generated parameters $\theta^a_{\text{gen}}$ and task vector $\mathbf{v}_{\mathcal{T}_*}$, in the conditional VAE, encoder models
\begin{equation}
q_\phi(\mathbf{z}\mid \theta^a_{\text{gen}},\mathbf{v}_{\mathcal{T}_*})
=
\mathcal{N}\!\left(
\mu_\phi([\theta^a_{\text{gen}};\mathbf{v}_{\mathcal{T}_*}]),
\sigma_\phi^2([\theta^a_{\text{gen}};\mathbf{v}_{\mathcal{T}_*}])\mathbf{I}
\right),
\end{equation}
and the decoder reconstructs aligned parameters:
\begin{equation}
\theta^a_{\text{aligned}} = \text{Dec}_\psi(\mathbf{z},\mathbf{v}_{\mathcal{T}_*}),
\quad
\mathbf{z}\sim q_\phi(\mathbf{z}\mid\cdot).
\end{equation}

The alignment objective is (Full info. in Appendix~\ref{sec:appendix_stage2})
\begin{equation}
\begin{aligned}
\mathcal{L}_{\text{align}}
=
\mathbb{E}_{q_\phi}
\left[
\left\|
\theta^a_{\text{gen}} - \theta^a_{\text{aligned}}
\right\|^2
\right]
+ \\
\lambda_{\text{KL}}
\KL\!\left(q_\phi(\mathbf{z}\mid\cdot)\,\|\,\mathcal{N}(0,\mathbf{I})\right)
\end{aligned}
\label{eq:alignment_loss}
\end{equation}

\subsection{Stage III: Task-Specific Refinement}

Given aligned parameters $\theta^{a}_{\mathrm{aligned}}$ from Stage~II, Stage~III performs lightweight, task-conditioned specialization. Rather than executing a fixed gradient rule, refinement is cast as a decision-making problem over a family of adaptation strategies:
$
\mathcal{A} \;=\; \{\texttt{TTL},\, \texttt{LoRA},\, \texttt{TTS},\, \texttt{Latent},\, \dots\},
$
where each $\alpha \in \mathcal{A}$ specifies a bounded inference-time transformation. The task-specialized adapter is produced via:
$
\theta^{a}_{*} \;=\; \theta^{a}_{\mathrm{aligned}} \;\oplus\; \texttt{Update}\!\left(\theta^{a}_{\mathrm{aligned}},\, \alpha\right).
$ FOCAL parameterizes a refinement policy $\pi_{\phi}$ over $\mathcal{A}$ and optimizes it through reinforcement learning:
$
\alpha^{*} \;=\; \arg\max_{\alpha \in \mathcal{A}} 
\;\mathbb{E}_{\alpha \sim \pi_{\phi}(\cdot \mid \tau)}\!\left[\,R(\tau, \alpha)\,\right],
$ 
where $\tau$ denotes the task context and $R$ evaluates refinement utility. Crucially, RL supervises the \emph{adaptation behavior}-how to adapt-rather than directly optimizing task outputs. Unlike prolonged online fine-tuning, FOCAL constrains refinement to bounded inference-time steps, yielding efficient task specialization. Extended discussion is provided in Appendix~\ref{sec:appendix_stage3_unified}.

\subsection{Computational Characteristics}

FOCAL decouples expensive meta-training from lightweight per-task adaptation. Foundation consolidation incurs a one-time cost amortized across all target tasks. At deployment, alignment requires a single VAE forward pass and refinement operates via bounded strategy selection-in contrast to bi-level methods (MAML-en-LLM, ABMLL) requiring inner-loop optimization per task, or self-evolution methods (SeRL) requiring repeated rollouts. Full complexity analysis is provided in Appendix~\ref{sec:computational_analysis}.

\begin{table}[!t]
\centering
\small
\renewcommand{\arraystretch}{1.1}
\begin{tabular}{lcccc}
\hline
\hline
\rowcolor{lightblue}
\textbf{Method} & \textbf{Mean} & \textbf{Std} & \textbf{Min} & \textbf{Max} \\
\hline
\multicolumn{5}{c}{\textit{Qwen2.5-0.5B-Instruct}} \\
\hline
MAML-en-LLM & 0.884 & 0.047 & 0.770 & 0.976 \\
\rowcolor{lightgreen}
\textbf{FOCAL (Ours)} & \textbf{0.749} & \textbf{0.116} & 0.476 & 0.940 \\
\hline
\end{tabular}
\caption{Pairwise gradient cosine similarity across 6 OOD tasks. \textbf{Lower mean with higher variance} indicates better task-specific differentiation.}
\label{tab:gradient_conflict_main}
\end{table}

\section{Behavioral Analysis}
\label{sec:behavioral_analysis}

Before presenting quantitative performance results, we first analyze the behavioral differences between FOCAL and bi-level baselines to validate our core hypothesis: \textbf{temporal separation eliminates gradient interference and enables genuine task-specific adaptation}. The analyses in this section demonstrate that FOCAL's performance gains arise from structurally resolving the coupled optimization conflict, not from incidental hyperparameter choices or additional capacity.

\paragraph{Gradient Conflict Analysis:}
\label{sec:gradient_analysis}

\begin{figure}[htbp]
    \centering
    \includegraphics[width=\linewidth]{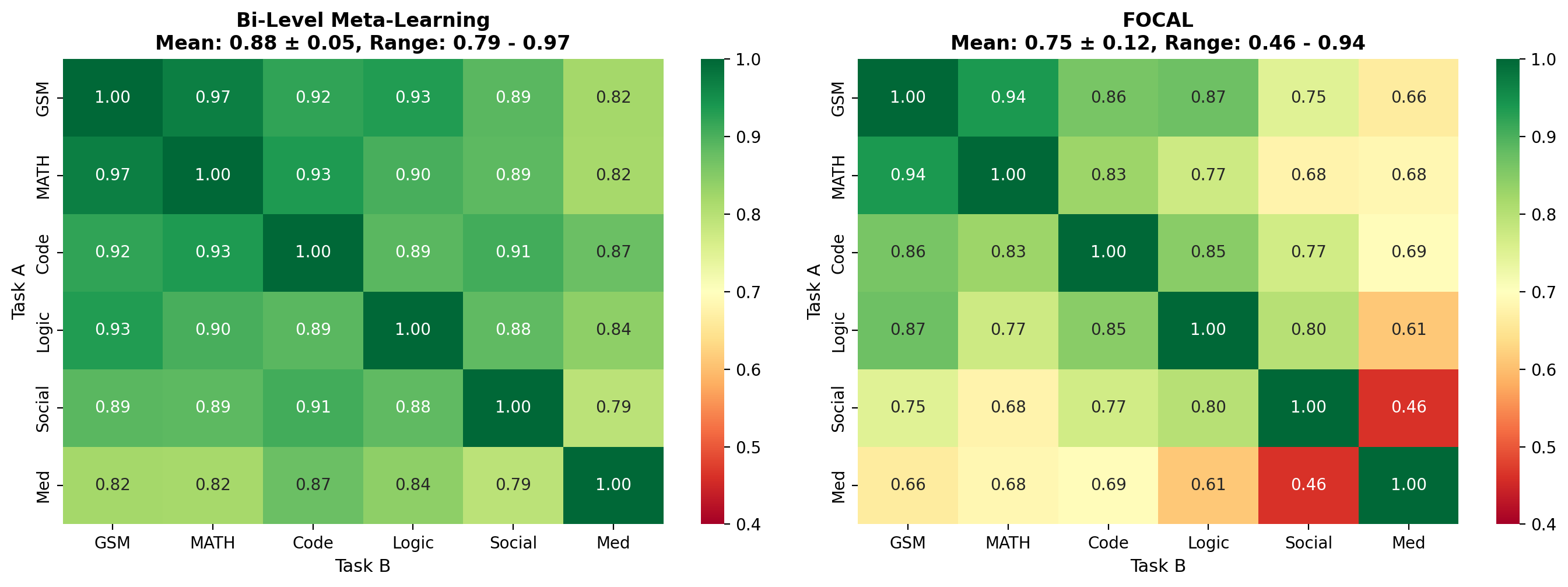}
    \caption{\textbf{Gradient Conflict Comparison.} 
    MAML-en-LLM (left) shows uniformly high similarity; FOCAL (right) exhibits wider variance with mathematics tasks clustering tightly (GSM-MATH: 0.94) while distant pairs diverge (Social-Medical: 0.46).
    }
    \label{fig:gradient_conflict_main}
\end{figure}

We analyze gradient structure across out-of-domain tasks by computing pairwise cosine similarity between task-specific gradient vectors. Higher similarity with lower variance indicates undifferentiated representations; lower similarity with higher variance suggests task-specific learning. MAML's gradients exhibit high mutual similarity (mean 0.884, std 0.047), confirming that coupled optimization produces undifferentiated representations. FOCAL shows lower mean (0.749) with higher variance (0.116), demonstrating that temporal separation preserves domain-specific optimization directions (Figure \ref{fig:gradient_conflict_main}, Table \ref{tab:gradient_conflict_main}).

\paragraph{LoRA Weight Sparsity and Structure:}
\label{sec:weight_analysis}

We analyze LoRA weight properties across six OOD tasks to characterize optimization dynamics. FOCAL exhibits \textbf{6.5$\times$ higher sparsity}, with 30\% lower L2 and 65\% lower L1 norms. This indicates selective parameter modifications: fewer parameters carry the adaptation signal with higher peak magnitudes, consistent with temporal separation enabling task-focused updates (Table \ref{tab:lora_weight_main}).

\begin{table}[htbp]
\centering
\small
\renewcommand{\arraystretch}{1.1}
\begin{tabular}{lccC{lightgreen}} 
\hline
\hline
\rowcolor{lightblue}
\textbf{Metric} & \textbf{MAML} & \textbf{FOCAL} & \textbf{Ratio} \\
\hline
\multicolumn{4}{c}{\textit{Qwen2.5-0.5B-Instruct}} \\
\hline
\textbf{Weight Sparsity} & 1.55\% & \textbf{10.01\%} & 6.5$\times$ higher \\
\textbf{L2 Norm} & 0.575 & \textbf{0.400} & 30\% lower \\
\textbf{L1 Norm} & 2512.1 & \textbf{866.1} & 65\% lower \\
\textbf{Max Weight} & 0.0017 & \textbf{0.0031} & 1.8$\times$ higher \\
\hline
\end{tabular}
\caption{LoRA weight analysis across 6 OOD tasks. FOCAL exhibits \textbf{6.5$\times$ higher sparsity} with lower norms but higher peak magnitudes-focused adaptation rather than diffuse updates.}
\label{tab:lora_weight_main}
\end{table}

\begin{figure}
    \centering
    \includegraphics[width=0.95\linewidth]{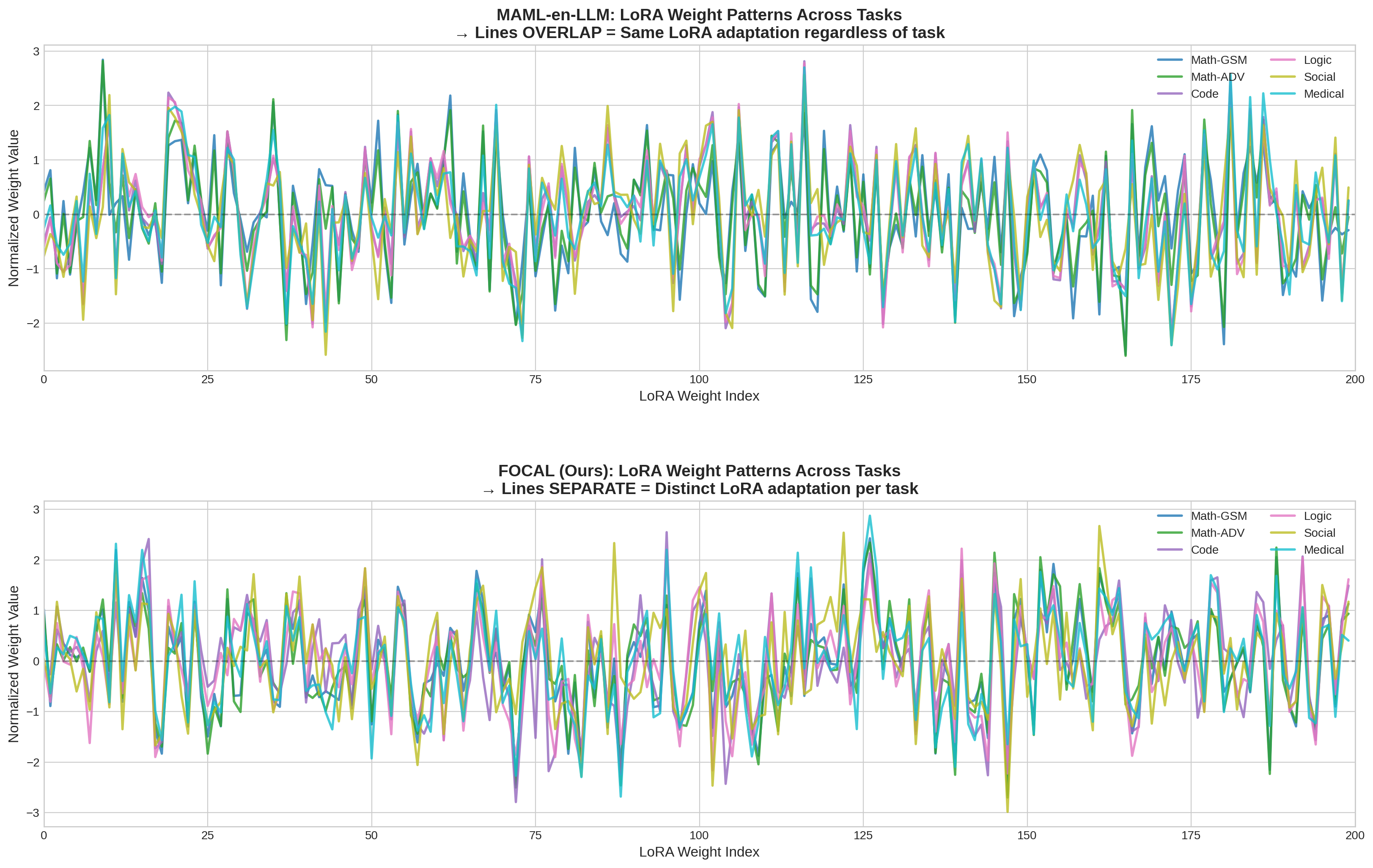}
    \caption{\textbf{LoRA Weight Pattern Visualization across 6 OOD Tasks.} 
    MAML-en-LLM (top) shows nearly identical weight patterns-\textit{lines overlap}-for all tasks, indicating a generic ``barcode-like'' adaptation that fails to specialize. FOCAL (bottom) displays clearly separated ``signatures'' for each domain (e.g., Code vs.\ Medical vs.\ Math), proving that temporal separation unlocks genuine task-specific parameter updates.
    }
    \label{fig:lora_patterns_main}
\end{figure}

\paragraph{Visual Evidence - Adaptation Signatures:}
\label{sec:visual_analysis}

\begin{figure}
    \centering
    \includegraphics[width=\linewidth]{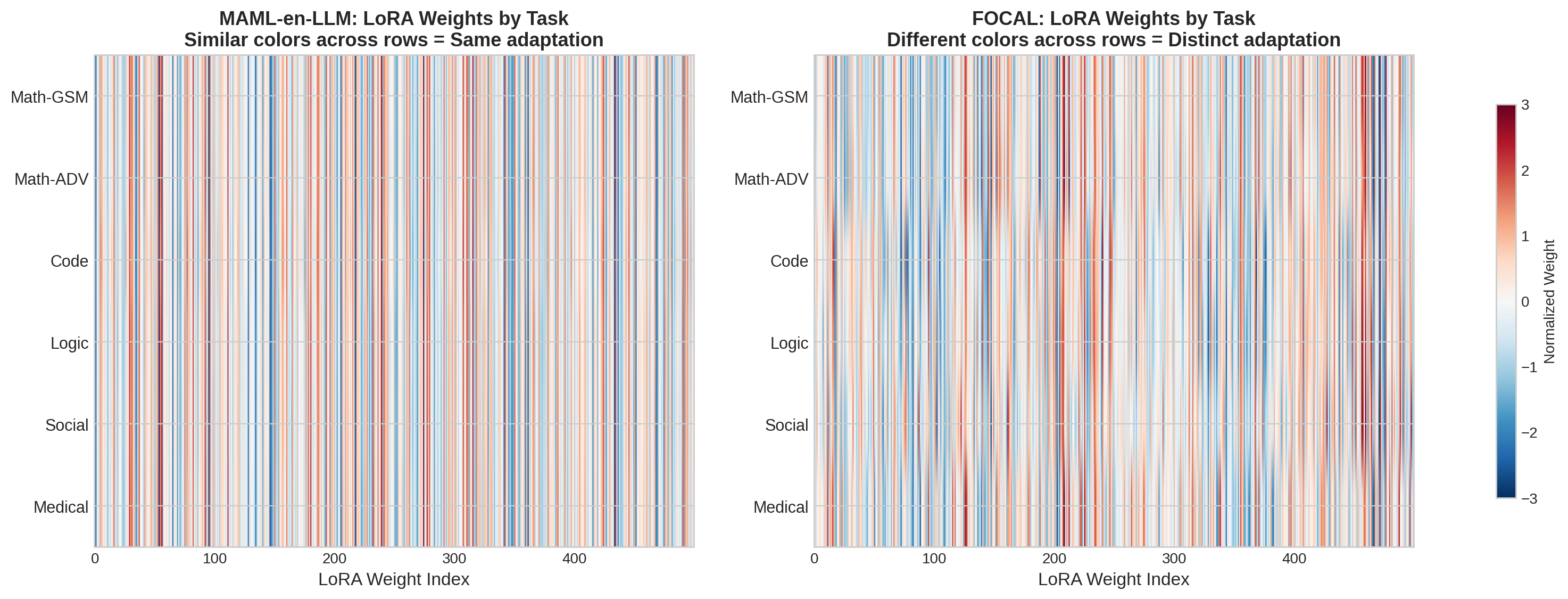}
    \caption{\textbf{LoRA Weight Heatmap.} 
    MAML-en-LLM (left) shows uniform vertical stripes-identical parameters across tasks (``compromise''). FOCAL (right) shows varied patterns, demonstrating task-specific adaptations.
    }
    \label{fig:lora_heatmap_appendix}
\end{figure}

We visualize LoRA parameter updates for Layer 12 across six OOD tasks by computing $\Delta W = \frac{\alpha}{r} BA$. MAML produces ``barcode-like'' patterns with identical weights across tasks (Figure~\ref{fig:lora_heatmap_appendix}: vertical stripes). FOCAL produces distinct ``signatures'' for each domain, visually confirming that temporal separation enables genuine task-specific specialization.

\paragraph{Task-Semantic Alignment Verification:}
\label{sec:alignment_verification}

We verify that Stage~2 preserves task semantics by computing pairwise cosine similarity between aligned LoRA parameters and VAE conditioning latents. Mathematics tasks exhibit 0.949 raw / 0.526 latent similarity, while JAMA (medical) shows near-zero similarity with math domains, confirming domain-appropriate separation.


\begin{table}
\centering
\small
\begin{tabular}{lcclc}
\hline
\hline
\rowcolor{lightyellow}
\multicolumn{5}{c}{\textbf{SeRL adaptation on Qwen2.5-0.5B-Instruct}} \\
\hline
\rowcolor{lightblue}
\textbf{In-Domain} & \textbf{ID Acc} & & \textbf{OOD} & \textbf{OOD Acc} \\
\hline
ARC-c      & 22.44  && GSM-8K        & 23.96 \\
\rowcolor{lightgray}
ARC-e      & 23.99  && MATH          & 24.66 \\
HellaSwag  & 25.04  && DivLogicEval  & 27.44 \\
\rowcolor{lightgray}
BoolQ      & 44.74     && SocialIQA     & 32.96 \\
PIQA       & 96.70  && CodeMMLU      & 26.26 \\
\rowcolor{lightgray}
WinoGrande & 49.57  && JAMA          & 12.38 \\
\hline
\end{tabular}
\caption{Poor performance (most scores $<$30\%), demonstrate the collapse of self-evolution when models lack sufficient foundational expertise to generate informative training curricula.}
\label{tab:qwen05b_serl_results}
\end{table}

\begin{table*}[!t]
\centering
\small
\renewcommand{\arraystretch}{1.08}
\begin{tabular}{lcccccc|c}
\rowcolor{lightyellow}
\hline
\multicolumn{8}{c}{\textit{\textbf{In-Domain Tasks}}} \\ 
\hline
\hline
\rowcolor{lightblue}
\textbf{Dataset} & ARC-c & ARC-e & HellaSwag & BoolQ & PIQA & WinoGrande & \textbf{Avg} \\
\hline
\multicolumn{8}{c}{} \\
\multicolumn{8}{c}{\textit{Qwen2.5-1.5B-Instruct}} \\
\hline
No Meta-Train LoRA & \textbf{74.5} & \underline{84.4} & 55.8 & 55.6 & 65.6 & 48.2 & 64.0 \\
Union Train LoRA & 63.2 & 73.9 & 48.9 & 55.1 & 47.8 & \textbf{61.3} & 58.3 \\
ABMLL      & 69.9 & 83.2 & 51.1 & \textbf{63.2} & 54.3 & 52.9 & 62.4 \\
MAML-en-LLM       & 66.0 & 84.3 & \textbf{59.3} & 58.7 & 68.1 & 56.8 & \underline{65.5}  \\
\hline
\rowcolor{lightgreen}
\textbf{FOCAL (Ours)} & \underline{73.7} & \textbf{88.4} & \underline{57.2} & \underline{58.8} & \textbf{70.7} & \underline{57.3} & \textbf{67.7} \\ 
\hline
\multicolumn{8}{c}{} \\
\multicolumn{8}{c}{\textit{Qwen2.5-0.5B-Instruct}} \\
\hline
No Meta-Train LoRA & 40.7 & 59.4 & 23.4 & 22.1 & 66.2 & 35.7 & 41.2 \\
Union Train LoRA & 39.7 & 47.4 & 26.3 & 14.7 & 51.1 & \underline{50.5} & 38.3 \\
ABMLL            & 37.6 & 54.4 & 26.5 & \textbf{62.2} & 37.6 & 34.5 & 42.1 \\
MAML-en-LLM & \underline{47.7} & \underline{63.7} & \underline{36.3} & 46.2 & \underline{67.7} & 50.1 & \underline{51.9}  \\
\hline
\rowcolor{lightgreen}
\textbf{FOCAL (Ours)}  & \textbf{55.5} & \textbf{74.7} & \textbf{48.3} & \underline{58.7} & 60.1 & \textbf{52.8}  & \textbf{58.4} \\
\hline

\multicolumn{8}{c}{} \\
\hline
\rowcolor{lightyellow}
\multicolumn{8}{c}{\textit{\textbf{Out-of-Domain Tasks}}} \\ 
\hline
\hline
\rowcolor{lightblue}
\textbf{Dataset} & GSM-8K & MATH & DivLogicEval & SocialIQA & CodeMMLU & JAMA & \textbf{Avg} \\
\hline
\multicolumn{8}{c}{} \\
\multicolumn{8}{c}{\textit{Qwen2.5-1.5B-Instruct}} \\
\hline
Union Train LoRA & 34.2 & 32.2 & 24.1 & 51.4 & 34.7 & 34.7 & 36.1 \\
ABMLL            & 28.7 & 15.9 & 26.9 & 66.3 & 39.6 & 28.5 & 34.3 \\
MAML-en-LLM            & \underline{35.6} & \underline{43.5} & \underline{31.2} & \underline{68.7}  &  \underline{42.3} &  \underline{32.5} & \underline{42.3} \\
\hline
\rowcolor{lightgreen}
\textbf{FOCAL (Ours)} & \textbf{51.4} & \textbf{46.9} & \textbf{31.4} & \textbf{69.5} & \textbf{44.6} & \textbf{41.5} & \textbf{47.5} \\
\hline
\multicolumn{8}{c}{} \\
\multicolumn{8}{c}{\textit{Qwen2.5-0.5B-Instruct}} \\
\hline
Union Train LoRA & 15.6 & 6.8 & 20.3 & 39.5 & 29.8 & 29.9 & 29.9 \\
ABMLL            & 20.4 & 7.1 & 23.7 & 53.1 & 28.2 & 16.8 & 24.9 \\
MAML-en-LLM            & \underline{29.1} & \textbf{26.3} & \underline{25.1} & \underline{54.9}  &  \underline{34.1} & \underline{26.4}  & \underline{32.6}  \\
\hline
\rowcolor{lightgreen}
\textbf{FOCAL (Ours)} & \textbf{30.3} & \underline{24.5} & \textbf{28.7} & \textbf{55.1} & \textbf{35.6} & \textbf{31.2} & \textbf{34.2} \\
\hline
\end{tabular}
\caption{In-domain and out-of-domain performance comparing FOCAL against baseline adaptation methods across general knowledge, common-sense, mathematical, logic, medical, social and coding reasoning benchmarks. \textbf{Bold}: best performance, \underline{underline}: second best.}
\label{tab:focal_results}
\end{table*}

\section{Experiments}
\label{sec:experiments}

\paragraph{Experimental Setup:} We evaluate Qwen2.5-0.5B-Instruct and Qwen2.5-1.5B-Instruct~\cite{qwen2025qwen25technicalreport}. All base model parameters are frozen and adaptation is performed exclusively via LoRA adapters. LoRA rank and parameter budget are identical across all methods. Foundation consolidation (Stage~1) is performed on six common-sense reasoning benchmarks:
ARC-Challenge, ARC-Easy, HellaSwag, BoolQ, PIQA and WinoGrande. These datasets are used only during meta-training and are disjoint from all evaluation tasks outside this set. We report both in-domain performance on the six training benchmarks and performance on
6 out-of-domain evaluation tasks spanning multiple domains, including mathematics (GSM-8K, MATH), logic (DivLogicEval), social reasoning (SocialIQA), coding (CodeMMLU) and medical question answering (JAMA Clinical Challenge). We compare FOCAL against the following adaptation strategies: (i) \textit{No Meta-Train LoRA}, which performs task-specific LoRA fine-tuning without meta-training;
(ii) \textit{Union Train LoRA}, which trains a single LoRA adapter on the union of all training tasks; (iii) \textit{MAML-en-LLM}~\citep{sinha2024maml}; (iv) \textit{ABMLL}~\citep{zhang2025amortizedbayesianmetalearninglowrank}. All baselines use the same LoRA parameterization and are trained under matched data and
compute budgets. Results for SeRL~\citep{fang2025serl} are included in Table \ref{tab:qwen05b_serl_results}. 


\begin{figure}[!t]
    \centering
    \includegraphics[width=\linewidth]{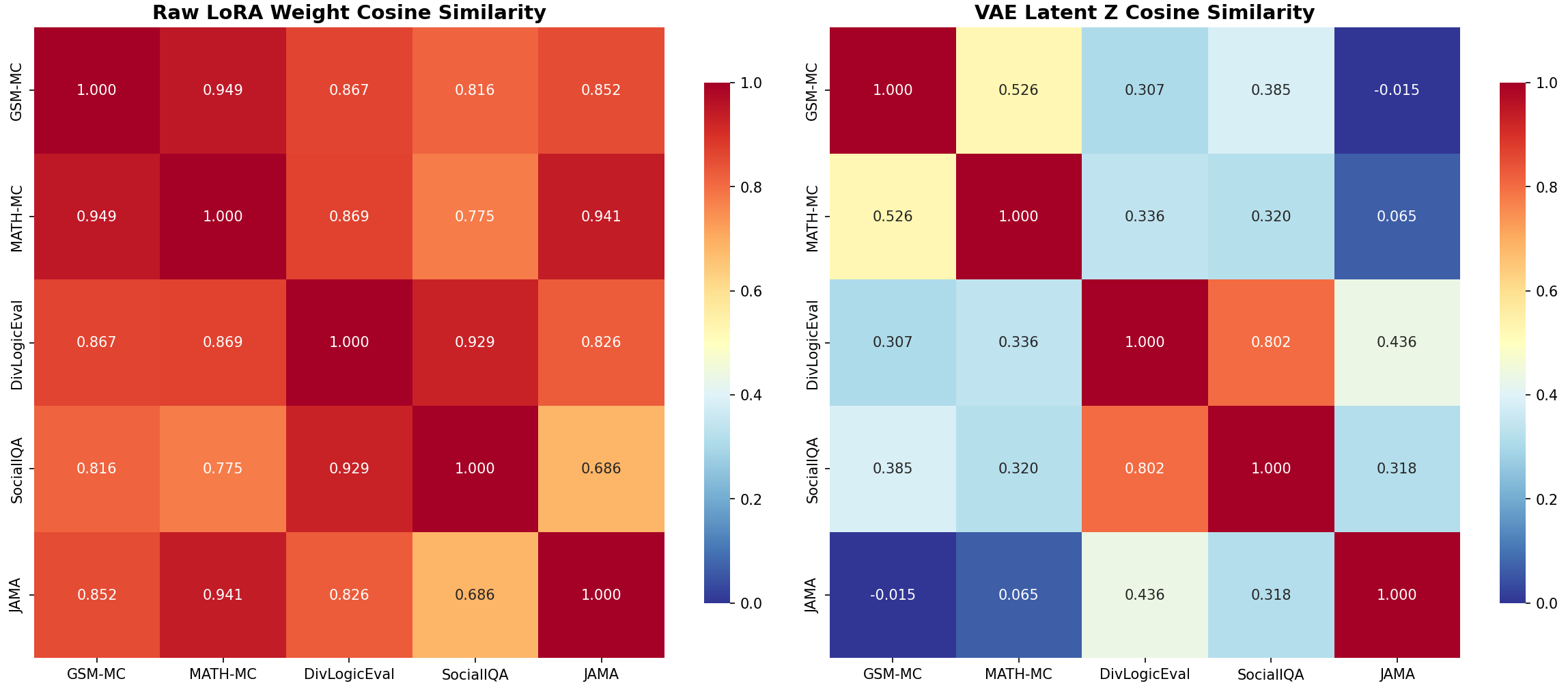}
    \caption{\textbf{Pairwise Similarity of Aligned LoRA Adapters.} 
    Similar domains cluster (GSM-MATH: 0.949 raw, 0.526 latent) while distant domains separate (JAMA-Math: near-zero latent), confirming semantic preservation.
    }
    \label{fig:lora_similarity_main}
\end{figure}

\begin{figure}
\centering
\includegraphics[width=0.95\linewidth]{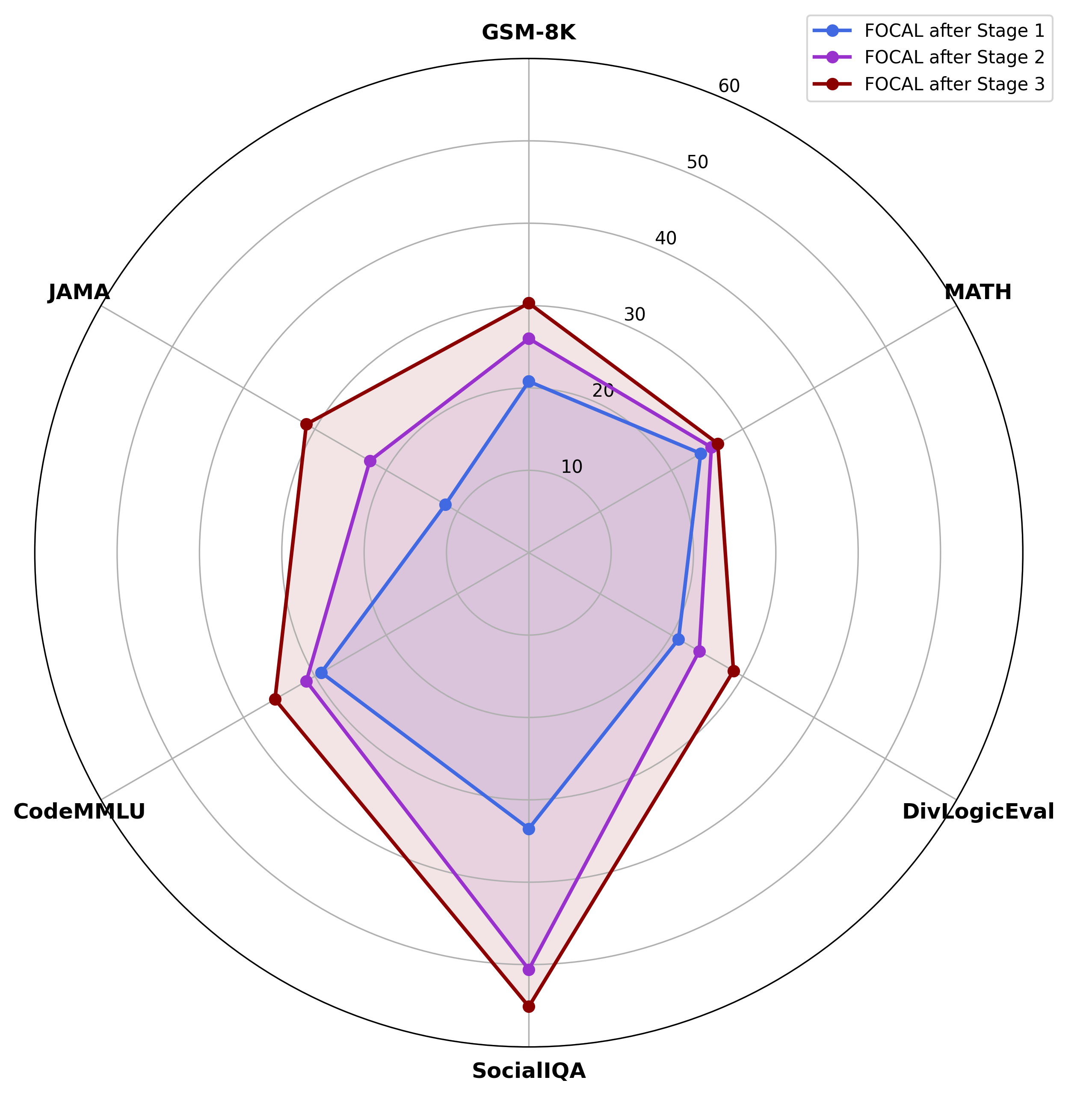}
\caption{Ablation showcasing the progressive improvement provided by each stage of FOCAL for Qwen2.5-0.5B-Instruct}
\label{fig:Ablation}
\end{figure}

\paragraph{Results:}

Table~\ref{tab:focal_results} reports performance across all benchmarks for both model
sizes. We report task-standard accuracy. FOCAL achieves the highest average in-domain performance on the six training tasks
for both Qwen2.5-1.5B and Qwen2.5-0.5B models. Relative to MAML-en-LLM, improvements range
from +2.2 to +6.5 points on average, while gains over ABMLL range from +5.3 to +16.3 points. Across out-of-domain benchmarks, FOCAL improves average performance relative to bi-level
meta-learning baselines on most tasks. The largest improvements are observed on GSM-8K and
MATH for the 1.5B model. For the 0.5B model, improvements are smaller and, on some datasets (e.g., MATH), performance is lower than the strongest baseline. These results indicate that the benefits of FOCAL are more pronounced at larger model scales.



\begin{table*}[t]
\centering
\small
\renewcommand{\arraystretch}{1.08}
\begin{tabular}{l|cccccc|c}
\hline
\rowcolor{lightyellow}
\multicolumn{8}{c}
{\textit{\textbf{In-Domain Tasks}}} \\ \hline
\hline
\rowcolor{lightblue}
\textbf{Dataset} & ARC-c & ARC-e & HellaSwag & BoolQ & PIQA & WinoGrande & \textbf{Avg} \\
\hline
\multicolumn{8}{c}{} \\
\multicolumn{8}{c}{\textit{Qwen2.5-1.5B-Instruct}} \\
\hline
Base Model 
& 71.5 
& 83.0 
& 50.9
& 56.3
& 45.8 
& 50.6 
& 59.6 \\

Generalization 
& \makecell[c]{73.0 \\ \small\textcolor{darkgreen}{(+2.1\%)}} 
& \makecell[c]{83.7 \\ \small\textcolor{darkgreen}{(+0.8\%)}} 
& \makecell[c]{56.2 \\ \small\textcolor{darkgreen}{(+10.4\%)}} 
& \makecell[c]{55.2 \\ \small\textcolor{darkred}{(-2.0\%)}} 
& \makecell[c]{56.4 \\ \small\textcolor{darkgreen}{(+23.1\%)}} 
& \makecell[c]{50.2 \\ \small\textcolor{darkred}{(-0.8\%)}} 
& \makecell[c]{62.5 \\ \small\textcolor{darkgreen}{(+4.9\%)}} \\

\rowcolor{lightgreen}
Adaptation 
& \makecell[c]{73.7 \\ \small\textcolor{darkgreen}{(+1.0\%)}} 
& \makecell[c]{88.4 \\ \small\textcolor{darkgreen}{(+5.6\%)}} 
& \makecell[c]{57.2 \\ \small\textcolor{darkgreen}{(+1.8\%)}} 
& \makecell[c]{58.8 \\ \small\textcolor{darkgreen}{(+6.5\%)}} 
& \makecell[c]{70.7 \\ \small\textcolor{darkgreen}{(+25.4\%)}} 
& \makecell[c]{57.3 \\ \small\textcolor{darkgreen}{(+14.1\%)}} 
& \makecell[c]{67.7 \\ \small\textcolor{darkgreen}{(+8.3\%)}} \\
\hline

\multicolumn{8}{c}{} \\
\multicolumn{8}{c}{\textit{Qwen2.5-0.5B-Instruct}} \\
\hline
Base Model 
& 38.3 
& 54.8 
& 26.5 
& 37.0 
& 16.6 
& 50.2 
& 37.2 \\

Generalization 
& \makecell[c]{42.7 \\ \small\textcolor{darkgreen}{(+11.5\%)}} 
& \makecell[c]{63.2 \\ \small\textcolor{darkgreen}{(+15.3\%)}} 
& \makecell[c]{25.9 \\ \small\textcolor{darkred}{(-2.3\%)}} 
& \makecell[c]{44.9 \\ \small\textcolor{darkgreen}{(+21.4\%)}} 
& \makecell[c]{47.6 \\ \small\textcolor{darkgreen}{(+186.7\%)}} 
& \makecell[c]{50.0 \\ \small\textcolor{darkred}{(-0.4\%)}} 
& \makecell[c]{45.7 \\ \small\textcolor{darkgreen}{(+22.9\%)}} \\

\rowcolor{lightgreen}
Adaptation 
& \makecell[c]{55.5 \\ \small\textcolor{darkgreen}{(+30.0\%)}} 
& \makecell[c]{74.7 \\ \small\textcolor{darkgreen}{(+18.2\%)}} 
& \makecell[c]{48.3 \\ \small\textcolor{darkgreen}{(+86.5\%)}} 
& \makecell[c]{58.7 \\ \small\textcolor{darkgreen}{(+30.7\%)}} 
& \makecell[c]{60.1 \\ \small\textcolor{darkgreen}{(+26.3\%)}} 
& \makecell[c]{52.8 \\ \small\textcolor{darkgreen}{(+5.6\%)}} 
& \makecell[c]{58.4 \\ \small\textcolor{darkgreen}{(+27.8\%)}} \\
\hline
\multicolumn{8}{c}{} \\
\hline
\rowcolor{lightyellow}
\multicolumn{8}{c}{\textit{\textbf{Out-of-Domain Tasks}}} \\ \hline \hline
\rowcolor{lightblue}
\textbf{Dataset} & GSM-8K & MATH & DivLogicEval & SocialIQA & CodeMMLU & JAMA & \textbf{Avg} \\
\hline
\multicolumn{8}{c}{} \\
\multicolumn{8}{c}{\textit{Qwen2.5-1.5B-Instruct}} \\
\hline
Base Model 
& 51.8 & 30.3 & 28.3 & 65.9 & 42.6 & 38.9 & 42.9 \\

Generalization 
& \makecell[c]{32.6 \\ \small\textcolor{darkred}{(-37.1\%)}} 
& \makecell[c]{40.1 \\ \small\textcolor{darkgreen}{(+32.3\%)}} 
& \makecell[c]{28.6 \\ \small\textcolor{darkgreen}{(+1.1\%)}} 
& \makecell[c]{68.6 \\ \small\textcolor{darkgreen}{(+4.1\%)}} 
& \makecell[c]{44.1 \\ \small\textcolor{darkgreen}{(+3.5\%)}} 
& \makecell[c]{39.5 \\ \small\textcolor{darkgreen}{(+1.5\%)}} 
& \makecell[c]{42.2 \\ \small\textcolor{darkred}{(-1.6\%)}} \\

\rowcolor{lightgreen}
Adaptation 
& \makecell[c]{51.4 \\ \small\textcolor{darkgreen}{(+57.7\%)}} 
& \makecell[c]{46.9 \\ \small\textcolor{darkgreen}{(+17.0\%)}} 
& \makecell[c]{31.4 \\ \small\textcolor{darkgreen}{(+9.8\%)}} 
& \makecell[c]{69.5 \\ \small\textcolor{darkgreen}{(+1.3\%)}} 
& \makecell[c]{44.6 \\ \small\textcolor{darkgreen}{(+1.1\%)}} 
& \makecell[c]{41.5 \\ \small\textcolor{darkgreen}{(+5.1\%)}} 
& \makecell[c]{47.5 \\ \small\textcolor{darkgreen}{(+12.6\%)}} \\
\hline

\multicolumn{8}{c}{} \\
\multicolumn{8}{c}{\textit{Qwen2.5-0.5B-Instruct}} \\
\hline
Base Model 
& 15.2 & 2.8 & 22.4 & 50.8 & 32.4 & 23.8 & 24.5 \\

Generalization 
& \makecell[c]{20.8 \\ \small\textcolor{darkgreen}{(+36.8\%)}} 
& \makecell[c]{24.1 \\ \small\textcolor{darkgreen}{(+760.7\%)}} 
& \makecell[c]{21.0 \\ \small\textcolor{darkred}{(-6.3\%)}} 
& \makecell[c]{33.5 \\ \small\textcolor{darkred}{(-34.1\%)}} 
& \makecell[c]{29.1 \\ \small\textcolor{darkred}{(-10.2\%)}} 
& \makecell[c]{11.7 \\ \small\textcolor{darkred}{(-50.8\%)}} 
& \makecell[c]{25.7 \\ \small\textcolor{darkgreen}{(+4.9\%)}} \\

\rowcolor{lightgreen}
Adaptation
& \makecell[c]{30.3 \\ \small\textcolor{darkgreen}{(+45.7\%)}} 
& \makecell[c]{24.5 \\ \small\textcolor{darkgreen}{(+1.7\%)}} 
& \makecell[c]{28.7 \\ \small\textcolor{darkgreen}{(+36.7\%)}} 
& \makecell[c]{55.1 \\ \small\textcolor{darkgreen}{(+64.5\%)}} 
& \makecell[c]{35.6 \\ \small\textcolor{darkgreen}{(+22.3\%)}} 
& \makecell[c]{31.2 \\ \small\textcolor{darkgreen}{(+166.7\%)}} 
& \makecell[c]{34.2 \\ \small\textcolor{darkgreen}{(+33.1\%)}} \\
\hline
\end{tabular}
\caption{Ablation study analyzing the contributions of generalization (Stage 1: Foundation Consolidation) and adaptation (Stages 2+3: Knowledge Alignment + Task Refinement) components in FOCAL. 
\textbf{Generalization} evaluates performance using LoRA parameters generated by the hyper-convolutional decoder $\mathcal{G}_\phi$ without alignment or refinement. \textbf{Adaptation} applies the full FOCAL pipeline: VAE-based alignment plus RL-based refinement to generated parameters. Percentages show relative improvement over the previous row.
}
\label{tab:ablation_studies}
\end{table*}
\paragraph{Ablation Studies:} We evaluate the contribution of FOCAL’s components by progressively removing stages of
the pipeline: (i) \textit{Stage~1 only}, which applies foundation consolidation without alignment or refinement;
(ii) \textit{Stages~1+2+3 (full FOCAL)};
(iii) \textit{Stages~2+3 applied to Stage~1 outputs}. Results are shown in Table~\ref{tab:ablation_studies}and Figure~\ref{fig:Ablation}. On in-domain tasks, Stage~1 alone improves over the frozen base model, indicating effective
\begin{table}[!b]
\centering
\small
\begin{tabular}{cccccc}
\hline
\rowcolor{lightyellow}
\multicolumn{6}{c}{\textit{\textbf{In-Domain Tasks}}} \\ 
\hline
\hline
\rowcolor{lightblue}
\textbf{Dataset} & ARC-c & ARC-e & HS & BoolQ & PIQA \\
\hline
\textbf{TTL} & 45.8 & 65.9 & 32.1 & 48.6 & \textbf{60.1} \\
\textbf{TTS} & 49.1 & 68.9 & \textbf{48.3} & 46.4 & 46.7 \\
\textbf{LoRA} & 44.1 & 61.8 & 31.9 & \textbf{58.7} & 18.9 \\
\textbf{Latent} & \textbf{55.5} & \textbf{74.7} & 28.7 & fail & 51.9 \\
\hline
\multicolumn{6}{c}{} \\
\hline
\rowcolor{lightyellow}
\multicolumn{6}{c}{\textit{\textbf{Out-of-Domain Tasks}}} \\ 
\hline
\hline
\rowcolor{lightblue}
\textbf{Dataset} & GSM & MATH & Logic & Social & Med \\
\hline
\textbf{TTL} & 24.1 & fail & 26.3 & 32.9 & \textbf{31.2} \\
\textbf{TTS} & 24.3 & \textbf{24.5} & 22.9 & \textbf{55.1} & 13.4 \\
\textbf{LoRA} & \textbf{30.3} & \textbf{24.5} & 26.6 & 31.5 & 14.3 \\
\textbf{Latent} & 23.9 & 24.2 & \textbf{28.7} & 32.5 & 21.8 \\
\hline
\end{tabular}
\caption{Performance comparison of various adaptation strategy configurations on Qwen2.5-0.5B-Instruct across In-Domain and Out-of-Domain benchmarks.}
\label{tab:qwen_performance}
\end{table}cross-task consolidation. However, removing alignment and refinement consistently reduces
performance relative to the full method. On several out-of-domain tasks, Stage~1 alone degrades performance, while the addition of alignment
and refinement recovers and, in most
cases, exceeds base-model accuracy. This behavior highlights the importance of explicit alignment and task-specific refinement in the adaptation pipeline. The particularly strong out-of-domain generalization on GSM-8K (+15.8 points vs MAML-en-LLM for 1.5B model) exemplifies that FOCAL produces focused, task-relevant parameter updates rather than diffuse adaptations: mathematical reasoning requires fundamentally different parameter adjustments than common-sense tasks and only temporal decoupling allows these distinct adaptations to emerge without contamination from conflicting optimization pressures. \\ 
\textbf{Limitations.}
Experiments focus on Qwen2.5 models (0.5B and 1.5B parameters); validation on larger models (e.g., 7B) and other LLM families would strengthen scalability claims. The evaluation is limited to single-turn benchmarks; multi-turn dialogue and interactive settings remain future work (Appendix~\ref{sec:limitations}).

\section{Conclusion}
\label{sec:conclusion}

This work identifies \textbf{temporal separation}-decoupling foundation consolidation from task-specific optimization-as a structural degree of freedom in LLM domain adaptation. We show that bi-level meta-learning's core limitation under heterogeneous domains is structural: coupled optimization forces shared parameters into ``compromise'' solutions that fail to specialize. FOCAL resolves this by algorithmically unrolling adaptation into three stages, with each operating on distinct optimization manifolds. Empirically, this produces 6.5$\times$ sparser, task-specific adaptation signatures and consistent gains over bi-level baselines on both in-domain and out-of-domain benchmarks. The key insight is that organizing \textit{when} learning pressures act-rather than jointly optimizing conflicting objectives-is a powerful lever for robust adaptation without sacrificing foundation knowledge.

\newpage
\bibliography{references1}

\bibliographystyle{icml2026}

\onecolumn

\aistatstitle{Appendix}
\appendix

\section{Navigation Index}
\label{sec:appendix_index}

\begin{table}[h!]
\centering
\small
\renewcommand{\arraystretch}{1.3}
\begin{tabular}{@{}p{0.08\linewidth}p{0.72\linewidth}c}
\toprule
\textbf{Section} & \textbf{Content} & \textbf{Pg Rf} \\
\midrule
\rowcolor{lightblue}
\multicolumn{3}{l}{\textbf{Reproducibility \& Experimental Validation}} \\
\ref{sec:notation} & \textbf{Notation and Symbols} - Comprehensive reference table for all mathematical symbols, notations and hyperparameters used throughout the paper & \pageref{sec:notation} \\
\rowcolor{lightgray}
\ref{sec:checklist} & \textbf{AISTATS Paper Submission Checklist} - Point-by-point responses addressing claims, reproducibility, ethics and novelty & \pageref{sec:checklist} \\
\ref{sec:ablation} & \textbf{Ablation Studies} - discussion about decomposing FOCAL's components: stage contributions, strategy families, alignment verification, gradient conflict, weight sparsity and visual analysis & \pageref{sec:ablation} \\
\rowcolor{lightgray}
\ref{sec:computational_analysis} & \textbf{Computational Complexity Analysis} - Per-stage cost analysis and comparison with bi-level meta-learning and self-evolution methods & \pageref{sec:computational_analysis} \\
\midrule
\rowcolor{lightblue}
\multicolumn{3}{l}{\textbf{Theoretical Foundations \& Related Work}} \\
\ref{sec:cognitive_foundations} & \textbf{Motivation and Cognitive Foundations} - Failure modes of coupled optimization, cognitive learning theory perspective on temporal separation & \pageref{sec:cognitive_foundations} \\
\rowcolor{lightgray}
\ref{sec:related} & \textbf{Related Work} - Comprehensive review of bi-level meta-learning, self-play evolution, model fusion, parameter-efficient fine-tuning and test-time training & \pageref{sec:related} \\
\midrule
\rowcolor{lightblue}
\multicolumn{3}{l}{\textbf{Implementation Details}} \\
\ref{sec:appendix_ckpt_collection} & \textbf{Stage 1: Foundation Consolidation} - LoRA checkpoint collection protocol, parameter tokenization, hyper-convolutional decoder architectures, hardware specifications & \pageref{sec:appendix_ckpt_collection} \\
\rowcolor{lightgray}
\ref{sec:appendix_stage2} & \textbf{Stage 2: Knowledge-Task Alignment} - Fusion VAE architecture, training procedure, inference pipeline, algorithmic formulation (Algorithm~\ref{alg:focal_stage2}) & \pageref{sec:appendix_stage2} \\
\ref{sec:appendix_stage3_unified} & \textbf{Stage 3: Task Refinement Methods} - Detailed specifications for RL training, Test-Time Learning, LoRA mixing, Test-Time Scaling and Latent Space Modification & \pageref{sec:appendix_stage3_unified} \\
\midrule
\rowcolor{lightblue}
\multicolumn{3}{l}{\textbf{Experimental Configuration}} \\
\rowcolor{lightgray}
\ref{sec:appendix_prompt} & \textbf{Strategy Generation Prompts} - Complete JSON schemas and prompting templates for RL-based strategy selection & \pageref{sec:appendix_prompt} \\
\ref{sec:baseline_hyperparams} & \textbf{Baseline Hyperparameters} - Full hyperparameter specifications for MAML-en-LLM and ABMLL baselines ensuring fair comparison & \pageref{sec:baseline_hyperparams}\\
\rowcolor{lightgray}
\ref{sec:appendix_datasets} & \textbf{Dataset Descriptions} - Detailed characterization of all in-domain and out-of-domain evaluation benchmarks & \pageref{sec:appendix_datasets} \\
\midrule
\rowcolor{lightblue}
\multicolumn{3}{l}{\textbf{Limitations \& Future Directions}} \\
\ref{sec:limitations} & \textbf{Limitations and Future Work} - Model scale coverage, PEFT method generalization, multi-turn settings, mechanistic interpretability, full-model modification and continual adaptation & \pageref{sec:limitations} \\
\bottomrule
\end{tabular}
\end{table}

\section{Motivation and Cognitive Foundations of Temporal Separation}
\label{sec:cognitive_foundations}

\subsection{Empirical Failure Modes of Current Approaches}

Current approaches to LLM domain adaptation exhibit recurring failure modes under task heterogeneity. Bi-level meta-learning jointly optimizes cross-task generalization and task-specific adaptation using shared parameters, forcing them to remain stable across tasks while simultaneously responding to task-specific gradients \cite{yu2020gradient, qin2023bi}. When task optima diverge, this coupling induces parameter interference and unstable adaptation, a phenomenon consistently observed under heterogeneous task distributions \cite{wallingford2022task, jeong2025resolving}. Self-play and self-evolution methods remove explicit coupling by relying on self-generated curricula and autonomous refinement, but inherit a complementary limitation: effective practice requires tasks calibrated to current competence and informative feedback, conditions that cannot be satisfied when curriculum quality is endogenously bounded by the learner's existing knowledge \citep{ericsson1993role,zhao2024model}. In specialized or out-of-distribution domains, this leads to uninformative supervision and negative transfer rather than progressive improvement \cite{briesch2023large,wang2026observations}.

These failures are structural rather than incidental. In bi-level optimization, the conflict between stability and plasticity follows directly from the nested objective formulation: increasing task-specific adaptability necessarily perturbs representations intended for cross-task generalization and no amount of regularization or capacity scaling eliminates this trade-off without altering the optimization structure itself \cite{ding2022stability,chen2023stability,zhang2024fine}. Likewise, self-play methods cannot be repaired by scaling synthetic data generation, because the quality of generated supervision is constrained by the learner's pre-aligned knowledge. More fundamentally, both paradigms assume that knowledge consolidated from source tasks can be directly reused in new semantic regimes-contradicting transfer-learning evidence that successful reuse requires an intermediate alignment phase before specialization \citep{singley1989transfer}. Analogous phenomena have been observed in modern neural systems, where task composition succeeds only when tasks are aligned or non-interfering and breaks down under contradictory regimes due to parameter interference and gradient sign disagreement \citep{li2025taskvector}.

The key insight motivating this work is that \textbf{consolidation, alignment and specialization impose incompatible requirements when optimized jointly}. Enforcing temporal separation between these roles avoids parameter interference by construction and prevents negative transfer arising from semantic mismatch.

\subsection{Cognitive Learning Theory Perspective}

Learning theory has long emphasized that effective adaptation requires matching instructional structure to a learner's current competence rather than optimizing all objectives simultaneously. Classical accounts of mastery learning and cognitive development argue that knowledge is acquired hierarchically: learners must first achieve competence in prerequisite concepts before advancing to dependent ones and new information must be incorporated through structured processes of assimilation and accommodation to reach a stable, equilibrated state \citep{w1971mastery, bloom1968learning,piaget1952origins}.

Empirical studies of transfer further show that knowledge acquired in one context cannot be reliably applied to another without appropriate representational mapping between source and target domains \citep{singley1989transfer}. Vygotsky's notion of the Zone of Proximal Development (ZPD) formalizes this constraint, predicting that learning breaks down when tasks are introduced either without sufficient alignment to prior knowledge or without appropriate scaffolding \citep{vygotsky1978mind}. Together, these theories anticipate a structural failure mode when consolidation, alignment and specialization are forced to co-occur \cite{chen2023three}.

Learning theory predicts that stable knowledge formation must precede alignment to new semantics, which in turn must precede specialization: mastery precedes transfer, integration precedes accommodation and scaffolding must be matched to current competence \citep{bloom1968learning,piaget1952origins,vygotsky1978mind}. FOCAL's three-stage design directly embodies this temporal ordering, providing the principled foundation for why decoupling these objectives improves adaptation robustness.




\section{Related Work}
\label{sec:related}

\textbf{Bi-Level Meta-Learning for LLMs}: Methods like MAML \citep{finn2017model}, MAML-en-LLM \citep{sinha2024maml} and ABMLL \citep{zhang2025amortizedbayesianmetalearninglowrank} employ nested optimization to learn initializations enabling rapid adaptation. While theoretically elegant, these approaches couple generalization and adaptation objectives, creating optimization tensions \citep{rajeswaran2019meta,ji2022theoretical}. These tensions have been analyzed in both theoretical and survey work, which document sensitivity to task heterogeneity and optimization instability in bilevel meta-learning objectives \citep{si2025meta}. FOCAL eliminates this coupling through temporal separation.

\textbf{Self-Play and Evolution}: Recent work on self-play reinforcement learning \citep{huang2026rzeroselfevolvingreasoningllm,fang2025serl, zweiger2025selfadaptinglanguagemodels,liu2025spiceselfplaycorpusenvironments,chen2025multiagentevolvellmselfimprove,he2025evotestevolutionarytesttimelearning,zhou2025evolvinglanguagemodelslabels,jiang2025metarlinducesexplorationlanguage,zhao2025absolutezeroreinforcedselfplay,sukhbaatar2017intrinsic} enables autonomous improvement through self-generated curricula. While minimizing supervision requirements, effectiveness depends critically on autonomous curriculum generation capability \citep{klink2020self}. FOCAL provides more structured foundational knowledge consolidation through explicit meta-training \citep{finn2017model,sinha2024maml}.

\textbf{Model Fusion and Parameter Alignment}: Methods for merging multiple fine-tuned models have 
emerged as alternatives to multi-task training \cite{zheng2025decoupleorthogonalizedatafreeframework,wan2024knowledgefusionlargelanguage}. Task vector arithmetic \citep{ilharco2022editing} 
enables composing model capabilities through weight-space operations. TIES-MERGING 
\citep{yadav2023ties} addresses inter-weight conflicts through pruning and sign resolution, while 
DARE \citep{yu2024language} applies sparsification before merging. Prior work identifies structural 
interference in task-vector merging arising from sign conflicts and parameter redundancy as a 
primary cause of performance degradation and proposes geometric heuristics such as sign resolution 
or sparsification to mitigate these effects \citep{gargiulo2025task,yadav2024matters}. FOCAL builds 
on these insights by employing a task-aware VAE to explicitly align generated parameters with target 
task semantics before refinement. Few prior works also combine conditional VAEs with 
meta-learning for latent-space alignment of LoRA parameters \cite{shao2025icmfusionincontextmetaoptimizedlora, shao2025incontextmetalorageneration}.

\textbf{Parameter-Efficient Fine-Tuning}: LoRA \citep{hu2021lora} and related adapter methods \citep{mao2024dora} enable efficient task-specific adaptation. Our work extends these techniques by addressing how to consolidate foundational knowledge across tasks and align it with target domains before application \citep{pang2024phased}. Unlike coupled bi-level approaches \citep{finn2017model,zhang2024introduction}, self-play methods, or static fusion techniques, FOCAL's three-stage design temporally separates foundation consolidation, knowledge-task alignment and task-specific refinement, providing the cognitive and optimization benefits of staged mastery learning \citep{pang2024phased,mermillod2013stability} with explicit domain alignment.

\textbf{Test-Time Training and Test-Time Learning.}
Test-time training was originally proposed in the context of computer vision as a general strategy for adapting models to distribution shift by updating parameters on unlabeled test inputs using auxiliary self-supervised objectives \citep{sun2020testtime,bartler2022mt3,acikgoz2025selfimprovingllmagentstesttime}. Subsequent work extends this paradigm to transformers and large language models, showing that gradient-based test-time updates on in-context demonstrations can empirically and theoretically improve in-context learning, reducing sample complexity and improving robustness to distribution mismatch \citep{akyurek2024surprising,gozeten2025provably,von2023transformers}. More recent test-time learning approaches focus specifically on LLMs, demonstrating that perplexity-based optimization of LoRA adapters on unlabeled target-domain inputs can yield substantial gains in domain adaptation without additional pre-training \citep{hu2021lora}. Orthogonal work studies restricted forms of test-time training for long-context inference, showing that targeted query-level updates can use inference-time compute more effectively than inference-only decoding strategies in retrieval-dominated regimes \citep{bansal2025qttt,yue2024inference}.

\section{Ablation Studies}

\subsection{Ablation Study 1}
\label{sec:ablation}

To understand the individual contributions of FOCAL's temporally separated components, we conduct an ablation study decomposing the system into:
\begin{itemize}
\item \textbf{Generalization (Stage 1)}: Foundation Consolidation via the hyper-convolutional parameter generator $\mathcal{G}_\phi$, producing LoRA parameters directly from task context without alignment or refinement
\item \textbf{Adaptation (Stages 2+3)}: Knowledge Alignment via the Fusion VAE combined with Task Refinement via RL-based strategy generation, applied to Stage 1 outputs
\end{itemize}

Table~\ref{tab:ablation_studies} presents results for both components separately and combined (full FOCAL). Generalization alone provides substantial gains over the base model on in-domain tasks (average +4.9\% for 1.5B, +22.9\% for 0.5B), demonstrating that foundation consolidation successfully learns effective cross-task adaptation patterns. However, adaptation stages (alignment + refinement) contribute critical further improvements (average +8.3\% for 1.5B, +27.8\% for 0.5B over generalization alone), particularly on challenging tasks: PIQA (+25.4\% for 1.5B, +26.3\% for 0.5B) and HellaSwag (+86.5\% for 0.5B after adaptation).

For out-of-domain tasks, the ablation reveals a striking pattern: generalization alone sometimes \textit{decreases} performance relative to the base model (e.g., GSM-8K: -37.1\% for 1.5B), indicating that raw consolidated knowledge from common-sense tasks can conflict with distant domain semantics like mathematical reasoning. The adaptation stages recover and substantially exceed base model performance (+57.7\% on GSM-8K for 1.5B), validating the critical role of Stage 2 (knowledge-task alignment via VAE) before Stage 3 (refinement). This confirms our hypothesis that explicit alignment is essential for robust out-of-domain transfer, answering RQ2: the three-stage paradigm enables generalization where single-stage approaches fail.

\subsection{Ablation Study 2: Task Specialization Analysis}
In this ablation study, we show that providing different adaptation strategy families is necessary in order to provide flexibility. Results from Table \ref{tab:qwen_performance} reveal that the different methods considered for adaptation in our work i.e., TTL (Test-Time Learning), TTS (Test-Time Scaling), LoRA (Two-Subspace Mixing LoRA) and Latent (Hidden Layer Output Optimization) are necessary for the optimizing the LLM performance in different downstream tasks. 


\subsection{Ablation Study 3: Task-Specific Alignment Analysis}
\begin{figure*}[t]
    \centering
    \includegraphics[width=0.8\linewidth]{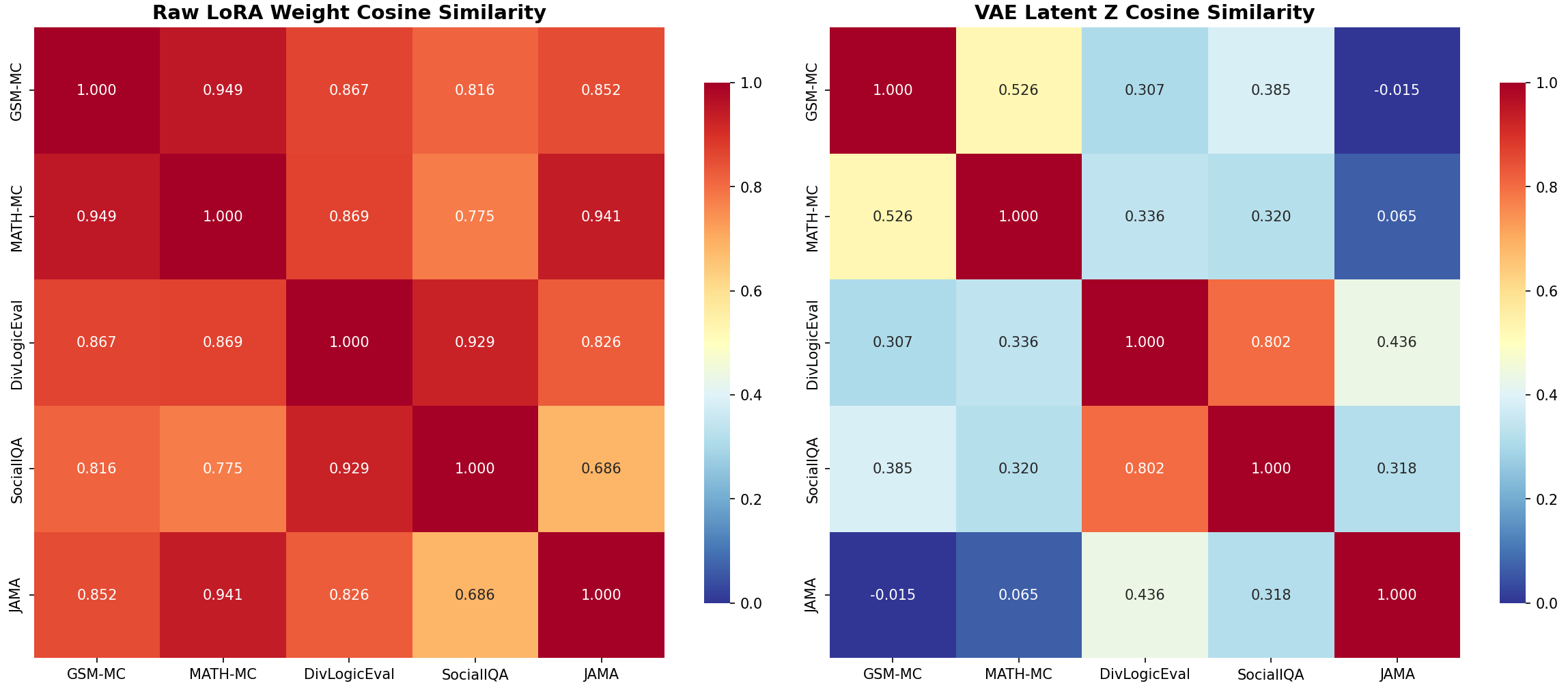}
    \caption{\textbf{Pairwise Cosine Similarity of Latent-Aligned LoRA Adapters Across Diverse Target Domains.} - (Left) Raw LoRA weight cosine similarity ($\sim$4.4M parameters). (Right) VAE latent space (Z) cosine similarity (512 dimensions).}
    \label{fig:ICML}
\end{figure*}

In this ablation study, we conduct a controlled experiment to determine if the resulting parameters after the knowledge-task alignment space actually respect target task semantics as expected. To determine, this we compute the cosine similarity between pairs of output flattened LoRA's after Stage 2 as well as between the corresponding conditioning latents for decoding by the VAE.  Based on the results for Qwen2.5-0.5B-Instruct model in Figure \ref{fig:ICML},we can see that similar domains such as mathematics (GSM-8K, MATH) indeed exhibit higher mutual similarity (0.949 raw, 0.526 latent) compared to their average similarity with non-mathematical domains (0.853 raw, 0.233 latent), supporting the hypothesis that domain semantics are preserved after latent alignment. Notably, JAMA (medical) shows near-zero or negative similarity with math domains in the latent space, indicating clear domain separation. The DivLogicEval–SocialIQA pair shows unexpectedly high latent similarity (0.802), potentially reflecting shared common-sense reasoning requirements.



\begin{figure*}[t]
    \centering
    \includegraphics[width=0.95\linewidth]{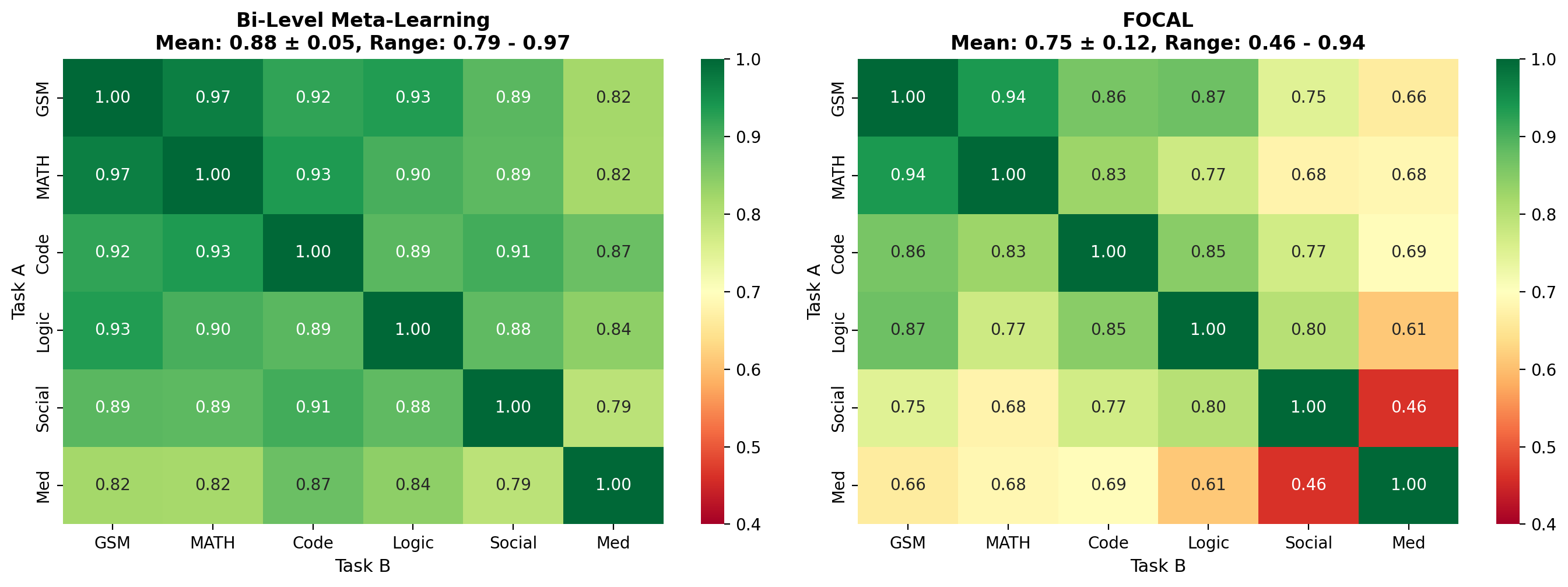}
    \caption{\textbf{Pairwise Gradient Cosine Similarity Across OOD Tasks.}}
    \label{fig:gradient_conflict}
\end{figure*}

\begin{figure*}[t]
    \centering
    \includegraphics[width=0.95\linewidth]{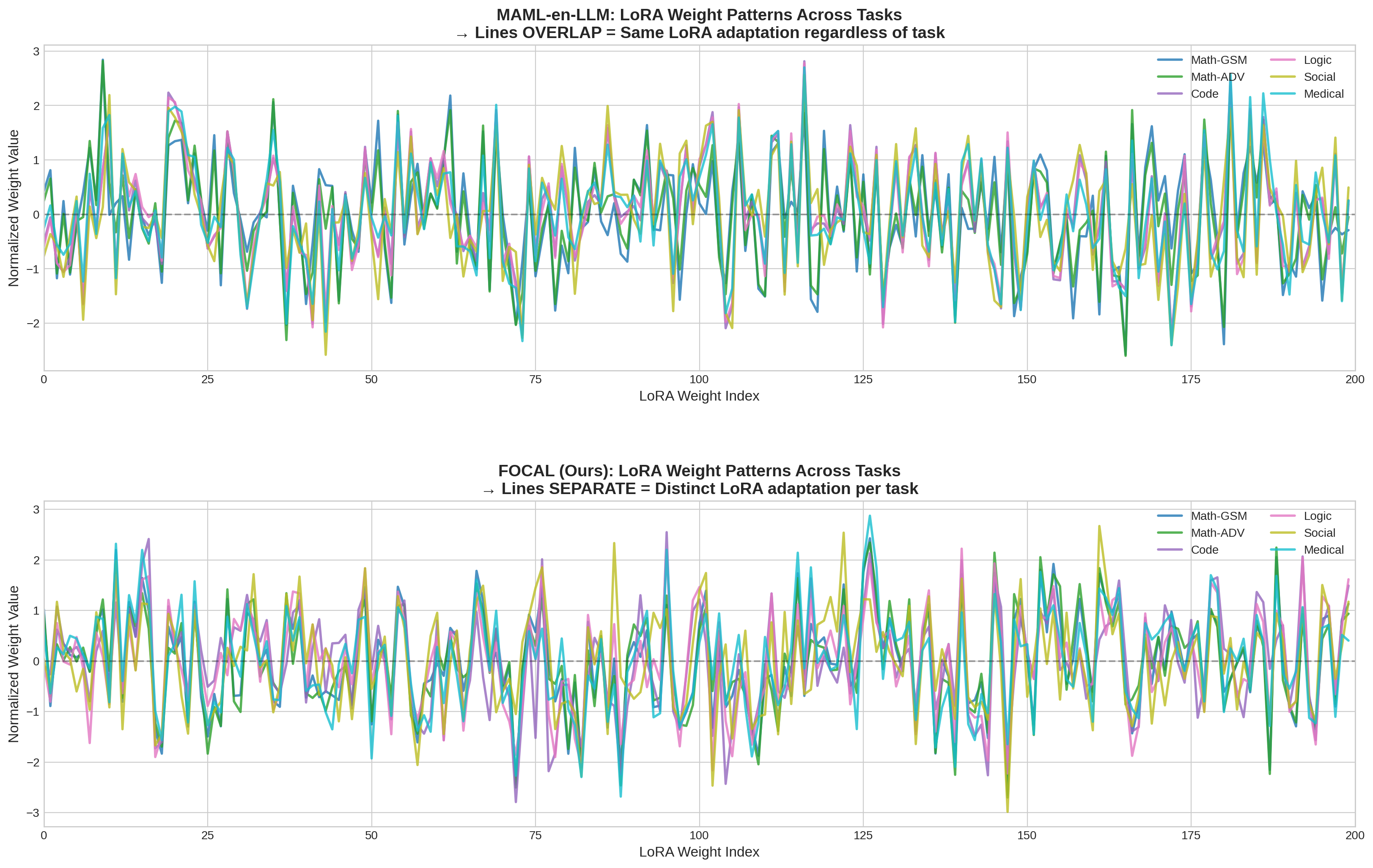}
    \caption{\textbf{LoRA Weight Pattern Visualization across 6 OOD Tasks.} MAML-en-LLM (top) shows nearly identical weight patterns (overlapping lines) for all tasks, indicating a generic, "barcode-like" adaptation. FOCAL (bottom) displays distinct, separated "signatures" for each task (e.g., Code vs. Medical), proving that temporal separation enables targeted task-specific parameter updates.}
    \label{fig:lora_patterns}
\end{figure*}

\begin{figure*}[t]
    \centering
    \includegraphics[width=0.95\linewidth]{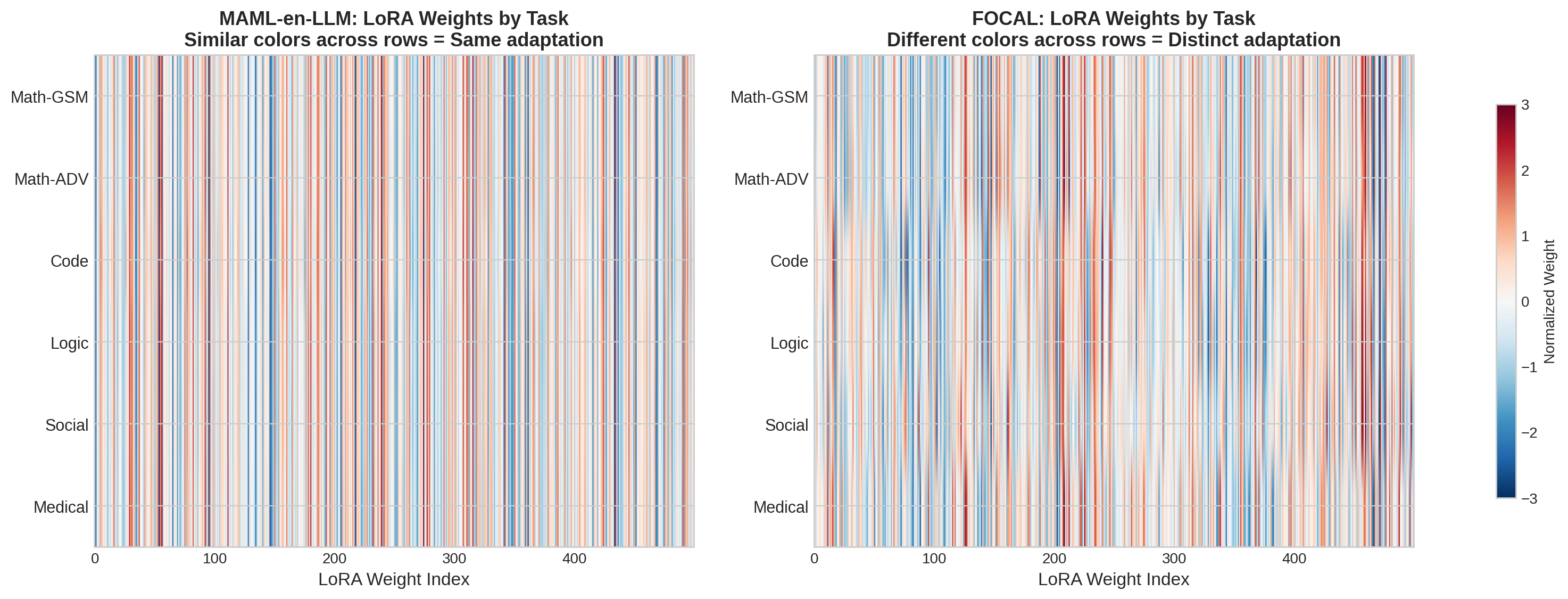}
    \caption{\textbf{LoRA Weight Heatmap.} Each row represents a task. MAML (left) exhibits vertical stripes, confirming identical parameter values across tasks. FOCAL (right) shows varied color patterns across rows, demonstrating distinct adaptations for different domains.}
    \label{fig:lora_heatmap}
\end{figure*}

\subsection{Ablation Study 4: Gradient Conflict Analysis}
To empirically validate our claim that FOCAL's temporal separation reduces optimization conflicts compared to coupled bi-level approaches, we conduct a gradient conflict analysis. We compute the cosine similarity between task-specific gradient vectors $\mathbf{g}_{\mathcal{T}_A}$ and $\mathbf{g}_{\mathcal{T}_B}$ for all pairs of out-of-domain tasks. Higher similarity indicates that gradients point in similar directions (less conflict), while lower similarity with higher variance suggests that the initialization captures more task-specific characteristics.
For each method, we load the task-adapted parameters-$\theta_{\text{MAML-en-LLM}}$ from the bi-level meta-learning checkpoint and $\theta_{\text{FOCAL}}$ from the Stage 2 VAE-aligned LoRA-and compute the gradient of the cross-entropy loss with respect to the LoRA parameters on a sample of each OOD task dataset. Table~\ref{tab:gradient_conflict_main} and Figure~\ref{fig:gradient_conflict} present the pairwise gradient cosine similarity statistics.



The results reveal a key insight: MAML's task-specific gradients exhibit high mutual similarity (mean 0.884) with low variance (std 0.047), indicating that the coupled optimization objective produces representations where task-specific characteristics are not well-differentiated-gradients from vastly different domains (e.g., mathematics vs. medical) still point in similar directions. This is consistent with our hypothesis that bi-level meta-learning's simultaneous generalization and adaptation optimization creates parameter interference. In contrast, FOCAL shows lower mean similarity (0.749) with higher variance (0.116), indicating that the temporally separated stages preserve task-specific semantics. The wider similarity range (0.476-0.940) demonstrates that FOCAL's aligned parameters appropriately capture domain differences: mathematics tasks (GSM-MC $\leftrightarrow$ MATH-MC: 0.937) cluster tightly, while semantically distant pairs (SocialIQA $\leftrightarrow$ JAMA: 0.463) properly diverge. This validates that FOCAL's Stage 2 knowledge alignment enables task-specific adaptation without the gradient interference inherent in coupled approaches.

\subsection{Ablation Study 5: LoRA Weight Analysis}
To further characterize the optimization dynamics of FOCAL versus coupled bi-level methods, we analyze the properties of the learned LoRA weight matrices across 6 OOD tasks. We examine weight sparsity, L2/L1 norms and magnitude distributions, hypothesizing that FOCAL's temporal separation enables more focused, task-specific parameter updates compared to MAML-en-LLM's diffuse compromise solutions caused by gradient interference.

Table~\ref{tab:lora_weight} presents the LoRA weight analysis results. The most striking finding is that FOCAL exhibits \textbf{6.5$\times$ higher weight sparsity} (10.0\% vs. 1.5\%), indicating that temporal separation enables more selective, sparse parameter modifications rather than diffuse updates affecting all parameters similarly.

\begin{table}[!t]
\centering
\small
\begin{tabular}{lccc}
\hline
\hline
\textbf{Metric} & \textbf{MAML} & \textbf{FOCAL} & \textbf{Interpretation} \\
\hline
\multicolumn{4}{c}{\textit{Qwen2.5-0.5B-Instruct}} \\
\hline
Weight Sparsity & 1.55\% & \textbf{10.01\%} & 6.5$\times$ higher \\
L2 Norm & 0.575 & \textbf{0.400} & 30\% lower \\
L1 Norm & 2512.1 & \textbf{866.1} & 65\% lower \\
Max Weight & 0.0017 & \textbf{0.0031} & Higher peak \\
\hline
\end{tabular}
\caption{LoRA weight analysis across 6 OOD tasks.}
\label{tab:lora_weight}
\end{table}

Additionally, FOCAL's LoRA weights show 30\% lower L2 norm and 65\% lower L1 norm, demonstrating more efficient parameter usage-fewer parameters carry the adaptation signal, but with higher peak magnitudes (max weight 0.0031 vs. 0.0017). This pattern is consistent with our theoretical analysis: MAML's bi-level optimization forces parameters to simultaneously satisfy conflicting task-specific gradients, resulting in diffuse, low-sparsity weight updates where adaptation information is spread across all parameters. In contrast, FOCAL's temporal separation allows the parameter generator to focus adaptation on task-relevant components, producing sparse, high-magnitude updates that efficiently capture task-specific knowledge.

\subsection{Ablation Study 6: Visual Activation Analysis}
To provide intuitive visual evidence of FOCAL's ability to generate task-specific adaptations, we visualize the learned LoRA parameter updates across six distinct OOD tasks. 

\textbf{Methodology:} For a representative transformer layer (Layer 12), we extract the learned LoRA matrices $A$ and $B$ for each task and compute the effective weight update $\Delta W = \frac{\alpha}{r} BA$. We then flatten this update matrix into a 1D vector and visualize the normalized values of the first 200 parameters.
\begin{itemize}
    \item In \textbf{Figure \ref{fig:lora_patterns}}, the x-axis represents the parameter index and the y-axis represents the normalized weight value. Each colored line corresponds to a different target task (e.g., Code, Medical, Math).
    \item In \textbf{Figure \ref{fig:lora_heatmap}}, we stack these flattened vectors as rows in a matrix, where color intensity indicates the parameter value.
\end{itemize}

This visualization acts as a "fingerprint" of the adaptation strategy: overlapping lines or vertical stripes indicate that the model is learning the \textit{same} parameters regardless of the task, whereas distinct lines or varied patterns indicate task-specific specialization.



The difference is striking. MAML-en-LLM produces ``barcode-like" patterns where the LoRA weights are identical across tasks (lines overlap perfectly in Figure \ref{fig:lora_patterns}, vertical stripes in Figure \ref{fig:lora_heatmap}). This visually confirms that coupled bi-level optimization forces the model into a single compromise solution. In contrast, FOCAL produces distinct "signatures" for each domain-the curves for Medical, Code and Math separate clearly and the heatmap shows varied patterns. This visual proof complements our quantitative findings, irrefutably demonstrating that FOCAL's temporal separation unlocks the capacity for genuine task-specific specialization.

\section{Computational Complexity Analysis}
\label{sec:computational_analysis}

We analyze the computational characteristics of FOCAL and compare it with
bi-level meta-learning and self-evolution–based adaptation methods.

\subsection{FOCAL}

\paragraph{Stage 1: Foundation Consolidation.}
Foundation consolidation performs supervised meta-training over a set of
training tasks $\{\mathcal{T}_i\}$ with datasets $\mathcal{D}_{\mathcal{T}_i}$.
This incurs a one-time cost of
\begin{equation}
O\!\left(\sum_i |\mathcal{D}_{\mathcal{T}_i}|\right),
\end{equation}
corresponding to standard LoRA fine-tuning runs used for checkpoint
collection and parameter generator training.
This cost is amortized across all future target tasks.

\paragraph{Stage 2: Knowledge-Task Alignment.}
For each target task, alignment requires a single forward pass through the
conditional VAE operating on generated LoRA parameters.
The computational cost scales linearly with the adapter parameter
dimension $D$:
\begin{equation}
O(D).
\end{equation}
No gradient-based optimization is performed at this stage.

\paragraph{Stage 3: Task-Specific Refinement.}
Task refinement operates at inference time using bounded update steps or
policy-based strategy selection.
Let $K$ denote the number of refinement steps.
The cost is
\begin{equation}
O(K \cdot D),
\end{equation}
with $K$ fixed and small in all experiments.

\subsection{Comparison to Prior Paradigms}

\paragraph{Bi-Level Meta-Learning.}
Methods such as MAML-en-LLM and ABMLL require executing inner-loop
optimization for each target task, incurring per-task costs of
\begin{equation}
O(K \cdot |\mathcal{D}_{\mathcal{T}_*}|),
\end{equation}
where $K$ is the number of inner-loop gradient steps.
This cost cannot be amortized and scales with the target dataset size.

\paragraph{Self-Evolution Methods.}
Self-play approaches such as SeRL avoid explicit meta-training but rely on
iterative self-generated rollouts and on-policy updates for each target
task.
As a result, their per-task cost grows with the number of self-play
iterations and sampled trajectories, often exceeding that of standard
fine-tuning in practice.

\paragraph{Summary.}
FOCAL shifts expensive optimization to a one-time consolidation stage and
limits per-task adaptation to lightweight forward passes and bounded
inference-time updates.
This yields substantially lower deployment-time cost compared to
bi-level meta-learning and self-evolution methods, particularly in
settings involving adaptation to many target tasks.

\section{Stage 1 : Foundational Knowledge Consolidation Module}
\label{sec:appendix_ckpt_collection}

This section provides additional implementation details for the foundation
consolidation stage (Stage~1) of FOCAL, focusing on (i) LoRA checkpoint
collection and (ii) hyper-convolutional decoder architectures.

\subsection{Prompt Encoding Tensor Structure}

In Eq.~(4), prompt embeddings are constructed as
\begin{equation}
\begin{aligned}
\mathbf{c}_i & = \text{Encoder}(p_i;\theta_{\text{enc}}), \\
\mathbf{C} & = [\mathbf{c}_1;\ldots;\mathbf{c}_N] \in \mathbb{R}^{B\times N\times L\times C}
\end{aligned}
\end{equation}

Here:
\begin{itemize}
\item $B$ denotes the batch size (number of tasks processed in parallel),
\item $N$ is the number of representative prompts sampled per task,
\item $L$ is the token sequence length of each prompt,
\item $C$ is the hidden embedding dimension of the frozen text encoder.
\end{itemize}

This tensorized representation follows the prompt-to-weights formulation
introduced in Drag-and-Drop LLMs (DnD) \citep{liang2025draganddropllmszeroshotprompttoweights},
and enables convolutional processing over task, prompt and token dimensions.
Since $B$ does not affect architectural design, it is omitted in subsequent
architecture descriptions.

\subsection{LoRA Checkpoint Collection Protocol}

FOCAL relies on a supervised prompt-to-weights mapping trained using LoRA
checkpoints collected from task-specific fine-tuning runs.
We adopt the checkpoint collection procedure proposed in DnD
\citep{liang2025draganddropllmszeroshotprompttoweights}.

Each checkpoint collection run consists of two phases:
\begin{itemize}
\item \textbf{Pretraining phase}: the base model is trained on the target dataset
for a fixed number of steps using a higher learning rate.
\item \textbf{Fine-tuning phase}: training continues with a lower learning rate,
and a LoRA checkpoint is saved at each step.
\end{itemize}

Except for learning rate and training steps, all other hyperparameters
(e.g., batch size, optimizer, data sampling strategy) are kept identical
between the two phases.
For datasets with fewer samples than the specified number, the full dataset
is used.

Table~\ref{tab:ckpt_collection} summarizes the checkpoint collection settings
for different task families.

\begin{table*}[!t]
\centering
\small
\begin{tabular}{lcccccc}
\hline
\hline
\multirow{2}{*}{\textbf{Task}} &
\multicolumn{4}{c}{\textbf{Pretraining}} &
\multicolumn{2}{c}{\textbf{Fine-Tuning}} \\
\cline{2-7}
 & Learning Rate & Steps & Batch Size & \# Samples
 & Learning Rate & Steps \\
\hline
Common Sense & $1\times10^{-4}$ & 75   & 32 & 5{,}000 & $1\times10^{-5}$ & 50 \\
\hline
\end{tabular}
\caption{Checkpoint collection settings for LoRA parameter generation}
\label{tab:ckpt_collection}
\end{table*}

\subsection{Parameter Tokenization}
\label{sec:appendix_tokenization}

We employ a parameter tokenization strategy following \cite{wang2025recurrent}, which transforms LoRA adapter weights into a sequence of uniform tokens suitable for processing by the generalization model. It involves, 

\paragraph{Layer-wise splitting \& normalization-}
Given complete LoRA adapter parameters $W$ spanning all layers, first parameters are segregated by layer index and then layer-wise normalization is applied to reduce distribution shifts across layers:
\begin{equation}
\begin{aligned}
    W \;\xrightarrow{\text{split by layer}}\; [w[1], \dots, w[I]] 
    \;\\ \xrightarrow{\text{normalize}}\;  [\hat{w}[1], \dots, \hat{w}[I]]
    \end{aligned}
\end{equation}

\paragraph{Uniform tokenization-}
Each normalized layer $\hat{w}[i]$ is then partitioned into contiguous, non-overlapping chunks of uniform size $k$ (with padding applied to the final chunk if necessary):
\begin{equation}
    \hat{w}[i] \xrightarrow{\text{tokenize}} K[i] = \bigl[k_i^{1}, k_i^{2}, \dots, \text{pad}\bigl(k_i^{J_i}\bigr)\bigr],
\end{equation}
where $J_i$ denotes the number of tokens for layer $i$ and $\text{pad}(\cdot)$ indicates zero-padding to achieve uniform token length $k$. Each checkpoint $W$ is then assigned a unique permutation state $S$ encoded as a one-hot vector. Each token is further augmented with 2D sinusoidal position embeddings. For the $j$-th token in layer $i$, $
    e_i^{j} = \text{PE}_{2D}(i, j),
$ is computed, 
where the first dimension encodes layer index $i$ and the second dimension encodes in-layer token position $j$. 

\begin{figure*}
    \centering
    \includegraphics[width=0.48\linewidth]{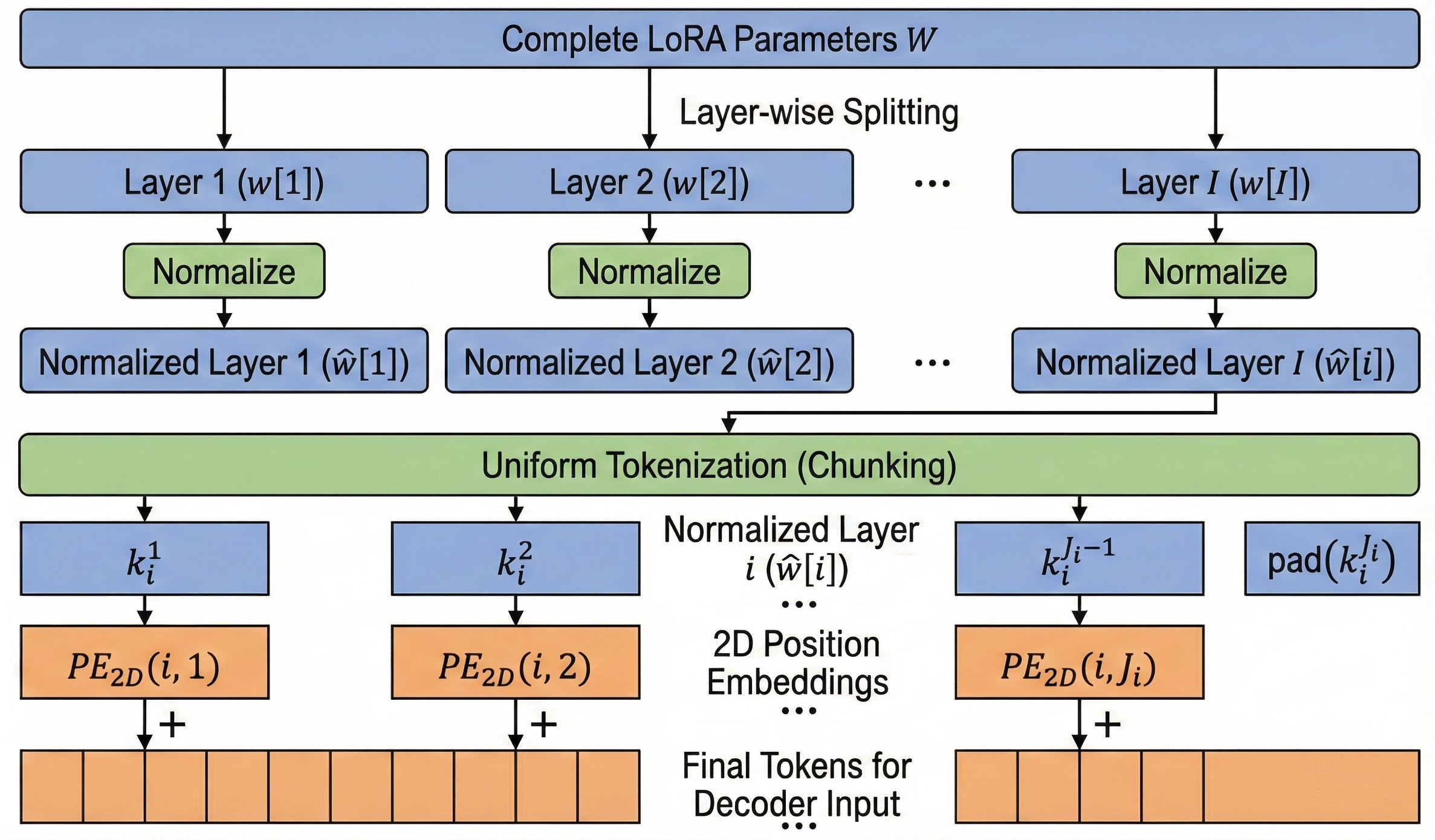} \hfill \includegraphics[width=0.45\linewidth]{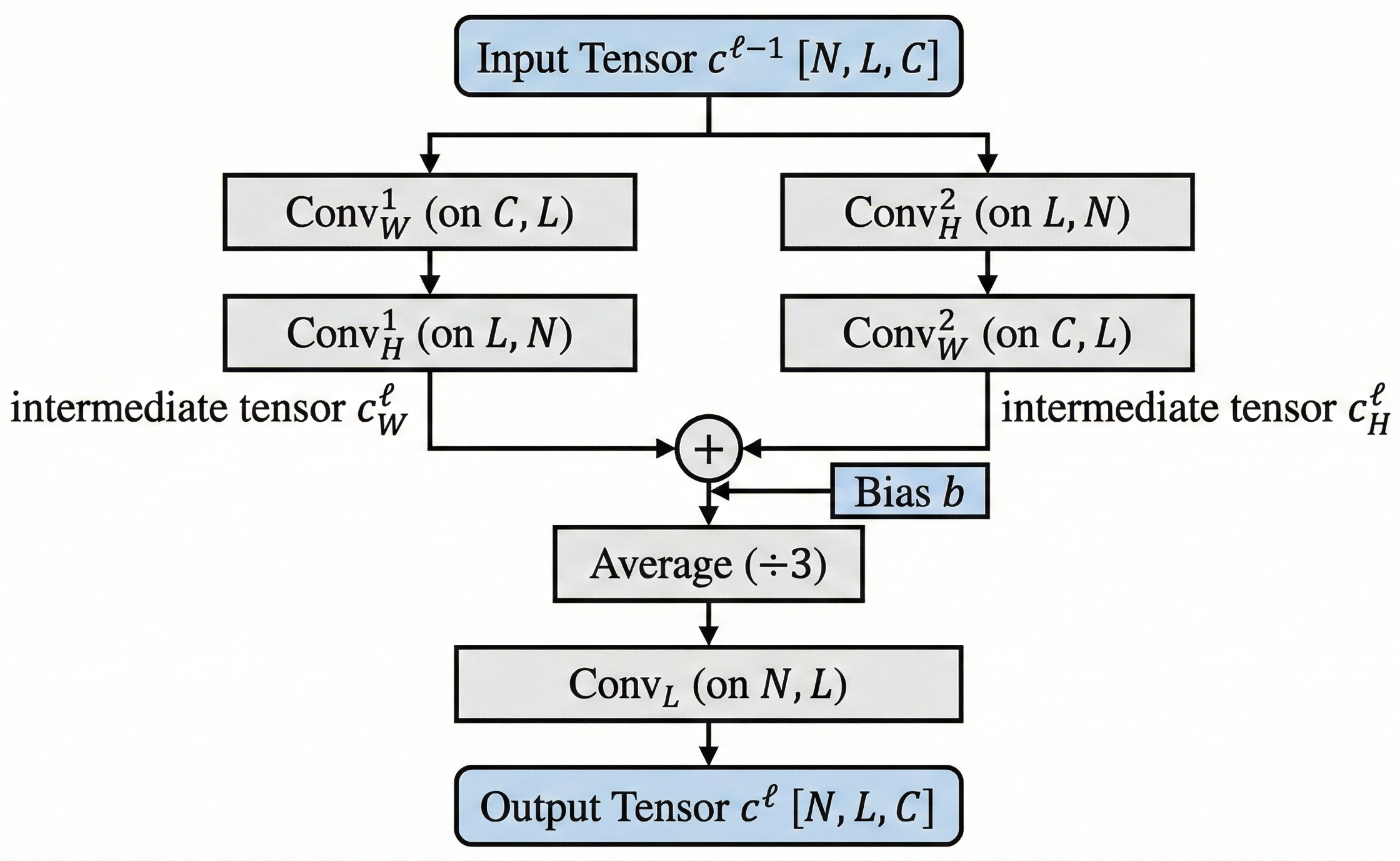}
    \caption{(a) Tokenization of LoRA parameters \textit{(left)} and (b) Foundational Knowledge Consolidation Module Architecture \textit{(right)}}
    \label{fig:PT_GM}
\end{figure*}

For Qwen2.5-0.5B-Instruct with LoRA rank $r=8$, each layer's LoRA matrices have dimensions $8 \times 896$. With token size $k=1024$, we obtain 7 tokens of size $8 \times 128$ per layer, with the final token padded to $10 \times 130$. For Qwen2.5-1.5B-Instruct with $r=16$, matrices of size $16 \times 1536$ decompose into 6 tokens of $16 \times 256$, padded to $18 \times 258$. These tokenization schemes balance information density with computational tractability.

\subsection{Hyper-Convolutional Decoder Architectures}

The hyper-convolutional decoder maps prompt embedding tensors
$\mathbf{C}\in\mathbb{R}^{N\times L\times C}$ to tokenized LoRA parameters.
We denote decoder architectures using a tuple $(N, L, C)$ representing
the input prompt dimension, token length and channel width respectively. Table~\ref{tab:model_archs} lists the decoder architectures used for different foundation model sizes.

\begin{table}[!t]
\centering
\small
\begin{tabular}{cc}
\hline
\hline
\textbf{Size} & \textbf{Channel Progression $(N,L,C)$} \\ 
\hline
0.5B &
$(n,384,384)\!\rightarrow\!(n,200,300)\!\rightarrow\!(n,100,256)$ \\
&
$(2n,50,200)\!\rightarrow\!(4n,50,200)\!\rightarrow\!(8n,25,200)$ \\
&
$(8n,10,200)\!\rightarrow\!(16n,10,200)\!\rightarrow\!(4296,8,128)$ \\
\hline 
1.5B &
$(n,384,384)\!\rightarrow\!(n,200,300)\!\rightarrow\!(n,100,256)$ \\
&
$(2n,50,200)\!\rightarrow\!(4n,50,200)\!\rightarrow\!(8n,25,200)$ \\
&
$(8n,10,200)\!\rightarrow\!(16n,10,200)\!\rightarrow\!(4508, 18, 258)$ \\
\hline
\end{tabular}
\caption{Hyper-convolutional decoder architectures used for LoRA parameter generation across model sizes ($n<128$)}
\label{tab:model_archs}
\end{table}

\subsection{Hardware and Compute.}

All experiments were conducted on a single HPC node running Ubuntu 22.04.1. The system was equipped with an AMD EPYC 8434P CPU (48 physical cores, 96 logical threads), 256\,GB of system RAM and four NVIDIA RTX A6000 GPUs, each with 48\,GB of dedicated VRAM. GPU-accelerated workloads were executed using CUDA 12.4 and all experiments were implemented in Python~3.12.11.

The same hardware configuration was used for all methods, including our approach and all baselines, ensuring identical compute conditions and avoiding hardware-induced advantages. No system-level optimizations or specialized infrastructure beyond standard single-node multi-GPU execution were employed; reported performance differences therefore reflect algorithmic effects rather than differences in computational resources.

\subsection{Hyperparameter Summary}

This section summarizes hyperparameters and configuration choices that are explicitly specified in the main paper and appendix, collected here for ease of reproducibility.

\paragraph{LoRA Configuration.}
All experiments use LoRA adapters with identical parameterization across methods.
For Qwen2.5-0.5B-Instruct, the LoRA rank is $r=8$, yielding adapter matrices of size $8\times896$.
For Qwen2.5-1.5B-Instruct, the rank is $r=16$, yielding matrices of size $16\times1536$.
LoRA adapters are applied to the query, key, value and output projections in attention layers, as well as the gate, up and down projections in MLP blocks.
All base model parameters remain frozen.

\paragraph{Foundation Consolidation (Stage~1).}
LoRA checkpoints used for training the hyper-convolutional parameter generator are collected using a two-phase procedure.
In the pretraining phase, models are trained for 75 steps with learning rate $1\times10^{-4}$.
In the fine-tuning phase, training continues for 50 steps with learning rate $1\times10^{-5}$.
Both phases use a batch size of 32 and up to 5{,}000 samples per dataset, as summarized in Table~\ref{tab:ckpt_collection}.

\paragraph{Prompt Encoding and Decoder Architecture.}
Task prompts are encoded using a frozen Sentence-BERT (all-MiniLM-L6-v2) encoder with maximum sequence length 384.
The hyper-convolutional decoder consists of cascaded convolutional blocks, each containing five convolutional layers, with channel progressions specified in Table~\ref{tab:model_archs}.




\subsection{Dataset Descriptions}
\label{sec:appendix_datasets}

We evaluate FOCAL on a diverse collection of benchmarks spanning
commonsense reasoning, mathematics, logic, social reasoning, medical
question answering and code understanding.
Following prior meta-learning and parameter-generation work
\citep{liang2025draganddropllmszeroshotprompttoweights},
we distinguish between \emph{in-domain} tasks used during foundation
consolidation and \emph{out-of-domain} tasks used solely for evaluation.

\paragraph{In-Domain Tasks.}
By in-domain tasks, we refer to tasks that are included during the
foundation consolidation stage (Stage~1), following a leave-one-out
meta-training protocol.
ARC-Challenge and ARC-Easy~\citep{clark2018thinksolvedquestionanswering}
contain grade-school-level multiple-choice science questions designed
to test elementary reasoning.
HellaSwag or HS ~\citep{zellers-etal-2019-hellaswag} evaluates commonsense
inference by requiring models to select the most plausible continuation
of a given context from adversarially constructed alternatives.
BoolQ~\citep{clark-etal-2019-boolq} consists of naturally occurring
yes/no questions derived from real-world passages.
PIQA~\citep{bisk2019piqareasoningphysicalcommonsense} focuses on physical
commonsense reasoning in everyday situations, requiring selection of
the most plausible solution.
WinoGrande~\citep{10.1145/3474381} is a large-scale dataset for
commonsense reasoning framed as a fill-in-the-blank task with binary
choices.

\paragraph{Out-of-Domain Tasks.}
Out-of-domain tasks are never used during foundation consolidation and
serve to evaluate robustness under domain shift.
GSM-8K~\citep{cobbe2021trainingverifierssolvemath} consists of grade-school
mathematical word problems requiring multi-step arithmetic reasoning.
MATH~\citep{hendrycks2021measuringmathematicalproblemsolving} contains
challenging competition-level mathematics problems spanning algebra,
geometry and number theory.
DivLogicEval~\citep{chung2025divlogicevalframeworkbenchmarkinglogical}
assesses logical reasoning through counterintuitive natural-language
questions designed to isolate pure logical inference.
SocialIQA~\citep{sap2019socialiqacommonsensereasoningsocial} evaluates
social and emotional commonsense reasoning in everyday interactions.
CodeMMLU~\citep{manh2025codemmlumultitaskbenchmarkassessing} is a
multitask benchmark for code understanding, covering program analysis,
bug detection and software engineering concepts across multiple
programming languages.
The JAMA Clinical Challenge~\citep{chen-etal-2025-benchmarking} consists
of expert-curated medical case questions with detailed explanations,
designed to evaluate clinical reasoning and decision-making.

\section{Stage 2: Knowledge-Task Alignment Module}
\label{sec:appendix_stage2}

This section provides detailed implementation information for the Fusion VAE used in Stage 2 (Knowledge-Task Alignment).

\subsection{Training Data Preparation}

The LoRA checkpoints collected during Stage 1 for training the parameter generator are reused for Fusion VAE training. For each checkpoint, we compute its corresponding task vector using the training dataset of that task. Specifically, LoRA parameters are flattened into 1D vectors for processing. Then, task vectors are computed as the difference between fine-tuned and pre-trained model outputs on task-specific prompts. Then training pairs $(l^{(i)}, v_{\mathcal{T}_i})$ are constructed from LoRA parameters and corresponding task vectors

\subsection{Fusion VAE Architecture}

The VAE employs a 1D convolutional encoder-decoder architecture:

\paragraph{Encoder.}
\begin{itemize}
\item 5-layer 1D CNN with channel progression $[1 \rightarrow 32 \rightarrow 64 \rightarrow 128 \rightarrow 256 \rightarrow 512]$
\item Kernel size: 4, Stride: 4
\item Adaptive average pooling to spatial dimension 32
\item Separate linear heads for mean $\mu$ and log-variance $\log\sigma^2$
\end{itemize}

\paragraph{Task Vector Integration.}
Task vectors are projected to 512 dimensions via a linear layer and concatenated with compressed LoRA features before latent encoding. The decoder receives both the sampled latent $\mathbf{z}$ and the projected task vector for reconstruction.

\paragraph{Decoder.}
Mirror architecture of the encoder using transposed convolutions, with final output matching the original LoRA parameter dimension.

\subsection{Training Procedure}

Training follows a meta-learning framework with the following hyperparameters:
\begin{itemize}
\item \textbf{Meta-epochs}: 4000
\item \textbf{Inner loop steps}: 1
\item \textbf{Inner learning rate}: $1 \times 10^{-3}$
\item \textbf{Meta learning rate}: $1 \times 10^{-4}$
\item \textbf{KL weight}: Annealed from 0 to 0.005 over training
\item \textbf{Optimizer}: Adam with default parameters
\end{itemize}

The loss function combines reconstruction error (MSE) and KL divergence regularization:
\begin{equation}
\mathcal{L}_{\text{VAE}} = \mathcal{L}_{\text{recon}} + \lambda_{\text{KL}} \cdot \mathcal{L}_{\text{KL}}
\end{equation}

\subsection{Algorithmic Formulation of Stage II Alignment}
\label{sec:stage2_algorithm}

For completeness, we provide the explicit optimization procedure used to train
the task-aware conditional VAE in Stage~II. The objective is to transform the
generated adapter parameters from Stage~I into semantically aligned parameters
that respect the target task geometry before refinement.

\vspace{0.3em}
\begin{algorithm}[t]
\caption{Stage II: Task-Conditioned Fusion Alignment via Conditional VAE}
\label{alg:focal_stage2}
\begin{algorithmic}[1]
\REQUIRE Training tasks $\{\mathcal{T}_i\}$, generator outputs $\theta^a_{\mathrm{gen}}$,
encoder/decoder parameters $(\phi,\psi)$, KL weight $\lambda_{\mathrm{KL}}$

\FOR{each alignment iteration}
    \STATE Sample task $\mathcal{T}_i \sim p(\mathcal{T})$
    \STATE Compute task semantic signature $\mathbf{v}_{\mathcal{T}_i}$

    \STATE Encode conditional posterior:
    \[
    (\mu_i,\sigma_i) \gets q_\phi\!\left(\mathbf{z}\mid
    \theta^a_{\mathrm{gen}},\mathbf{v}_{\mathcal{T}_i}\right)
    \]

    \STATE Sample latent:
    \[
    \mathbf{z}_i \sim \mathcal{N}(\mu_i,\mathrm{diag}(\sigma_i^2))
    \]

    \STATE Decode aligned adapter:
    \[
    \theta^a_{\mathrm{aligned}}
    \gets \mathrm{Dec}_\psi(\mathbf{z}_i,\mathbf{v}_{\mathcal{T}_i})
    \]

    \STATE Reconstruction loss:
    \[
    \mathcal{L}_{\mathrm{recon}}
    \gets \left\|\theta^a_{\mathrm{gen}} - \theta^a_{\mathrm{aligned}}\right\|^2
    \]

    \STATE KL regularization:
    \[
    \mathcal{L}_{\mathrm{KL}}
    \gets \KL\!\left(q_\phi(\mathbf{z}\mid\cdot)\;\|\;\mathcal{N}(0,I)\right)
    \]

    \STATE Full alignment objective:
    \[
    \mathcal{L}_{\mathrm{align}}
    \gets \mathcal{L}_{\mathrm{recon}}
    + \lambda_{\mathrm{KL}}\mathcal{L}_{\mathrm{KL}}
    \]

    \STATE Update encoder/decoder:
    \[
    (\phi,\psi) \leftarrow (\phi,\psi) - \eta\nabla_{\phi,\psi}\mathcal{L}_{\mathrm{align}}
    \]
\ENDFOR

\STATE \textbf{Return:} aligned adapter distribution
$\theta^a_{\mathrm{aligned}}$ for downstream refinement.
\end{algorithmic}
\end{algorithm}

\subsection{Inference Pipeline}

At inference time for an unseen task:
\begin{enumerate}
\item \textbf{Initial LoRA Generation}: Generate initial LoRA parameters using the Stage 1 parameter generator from target task prompts
\item \textbf{Task Vector Computation}: Compute task vector from target task prompts using the pre-trained model
\item \textbf{VAE Encoding}: Pass generated LoRA parameters and task vector through the Fusion VAE encoder to obtain latent representation
\item \textbf{Aligned Decoding}: Sample from the latent distribution and decode conditioned on the task vector to obtain aligned LoRA parameters
\end{enumerate}

This process ensures that the output LoRA parameters are semantically aligned with the target task while preserving the foundational knowledge consolidated in Stage 1.

\section{Stage 3: Task-Specific Refinement}
\label{sec:appendix_stage3_unified}

This section provides a comprehensive treatment of the four adaptation strategy families available in Stage~III of FOCAL: Test-Time Learning (TTL), Two-Subspace Mixing LoRA, Test-Time Scaling (TTS) and Latent Space Modification. Each strategy represents a bounded inference-time transformation that can be selected by the reinforcement learning-based refinement policy $\pi_\phi$ to optimize task-specific performance.

Recall from Section~\ref{sec:methodology} that refinement is cast as a decision-making problem:
\begin{equation}
\alpha^{*} = \arg\max_{\alpha \in \mathcal{A}} \;\mathbb{E}_{\alpha \sim \pi_{\phi}(\cdot \mid \tau)}\!\left[\,R(\tau, \alpha)\,\right],
\end{equation}
where each $\alpha \in \mathcal{A} = \{\texttt{TTL}, \texttt{LoRA}, \texttt{TTS}, \texttt{Latent}, \dots\}$ specifies a concrete adaptation operator with an explicit hyperparameter configuration. The strategy model emits structured JSON outputs that are parsed deterministically at deployment.

\subsection{Test-Time Learning (TTL)}
\label{sec:ttl_method}

Test-Time Learning adapts the model using only unlabeled test inputs by minimizing input perplexity. The key insight is that reducing perplexity on a question $x$ implicitly improves answer quality when the question-answer pair is semantically aligned. Let $f_{\Theta}$ be a pretrained autoregressive LLM with frozen base parameters $\Theta$. Given unlabeled test inputs $\mathcal{D}_{\mathrm{Test}}=\{x_j\}_{j=1}^{M}$, TTL adapts the model by updating only lightweight LoRA parameters $\Delta\Theta$, yielding adapted parameters $\tilde{\Theta}=\Theta+\Delta\Theta$. For token sequence $x=(x_1,\dots,x_T)$, perplexity is defined as:
\begin{equation}
\mathcal{P}(x;\Theta) = \exp\!\Big(-\frac{1}{T}\sum_{t=1}^{T}\log p(x_t\mid x_{1:t-1};\Theta)\Big).
\end{equation}
Since ground-truth answers $y$ are unavailable at test time, TTL minimizes \emph{input} perplexity: $\min_{\Theta}\mathcal{P}(x;\Theta)$. Not all test samples contribute equally. TTL uses a perplexity-based selection weight that prioritizes high-perplexity samples:
\begin{equation}
S(x)=\lambda\cdot \exp\!\big(\log\mathcal{P}(x;\Theta)-\log\mathcal{P}_0\big)\, \mathbb{I}_{\{\mathcal{P}(x;\Theta)>\mathcal{P}_0\}}(x),
\end{equation}
where $\mathcal{P}_0$ is a threshold and $\lambda$ is a scaling constant. Low-perplexity samples are excluded ($S(x)=0$), focusing adaptation on samples where the model is most uncertain. To prevent catastrophic forgetting and reduce compute, TTL updates only low-rank parameters $\Delta\Theta=\mathcal{B}\mathbf{A}$, yielding the weighted objective:
\begin{equation}
\min_{\Delta\Theta}\;S(x)\,\mathcal{P}(x;\Theta+\Delta\Theta).
\end{equation}

\paragraph{Configuration Schema.}
\begin{verbatim}
{
  "family": "TTT",
  "ttl_steps": <integer>,   
  // number of optimization steps
  "learning_rate": <float>,   
  // optimizer learning rate
  "batch_size": <integer>,     
  // samples per update
  "shuffle_data": <boolean>   
  // whether to shuffle test inputs
}
\end{verbatim}

\begin{algorithm}[t]
\caption{TTL: Test-Time Learning via Weighted Perplexity Minimization}
\label{alg:ttl_unified}
\begin{algorithmic}[1]
\REQUIRE Test batch $\mathcal{X}=\{x_b\}_{b=1}^{B}$, pretrained LLM $f_{\Theta}$, LoRA params $\Delta\Theta$, threshold $\mathcal{P}_0$
\STATE Initialize LoRA: $\mathbf{A}\sim\mathcal{N}(0,\sigma^2)$, $\mathcal{B}=0$
\STATE $\tilde{\Theta}\leftarrow \Theta+\Delta\Theta$
\FOR{each batch $\mathcal{X}$}
    \STATE Compute perplexities $\mathcal{P}(x_b;\tilde{\Theta})$
    \STATE Compute weights $S(x_b)$; exclude low-perplexity samples
    \STATE Update $\Delta\Theta$ by minimizing $\sum_{b=1}^{B} S(x_b)\,\mathcal{P}(x_b;\tilde{\Theta})$
\ENDFOR
\STATE \textbf{Return:} adapted model $f_{\Theta+\Delta\Theta}$
\end{algorithmic}
\end{algorithm}

\subsection{Two-Subspace Mixing LoRA}
\label{sec:lora_method}

This strategy enhances standard LoRA by enabling subspace interaction through a fixed butterfly mixing factor, providing richer representational capacity without additional trainable parameters.

\paragraph{LoRA as Subspace Composition.}
For frozen pretrained weights $\mathbf{W}_0\in\mathbb{R}^{d_1\times d_2}$ and input $x$, standard LoRA computes:
\begin{equation}
x\mathbf{W}_0 + x\Delta\mathbf{W} = x\mathbf{W}_0 + x\mathbf{A}\mathbf{B},
\end{equation}
with $\mathbf{A}\in\mathbb{R}^{d_1\times r}$, $\mathbf{B}\in\mathbb{R}^{r\times d_2}$ and $r\ll\min(d_1,d_2)$. Decomposing into rank-1 components:
\[
\mathbf{A} = [\mathbf{A}_1, \mathbf{A}_2, \ldots, \mathbf{A}_r], \quad \mathbf{B}^\top = [\mathbf{B}_1^\top, \mathbf{B}_2^\top, \ldots, \mathbf{B}_r^\top],
\]
vanilla LoRA can be viewed as:
\begin{equation}
x\mathbf{A}\mathbf{B} = x\sum_{i=1}^{r} \mathbf{A}_i\mathbf{B}_i = x\mathbf{A}\mathbf{I}_{r\times r}\mathbf{B}.
\end{equation}

\paragraph{Two-Subspace Mixing.}
The two-subspace mixing variant replaces the identity mixer with a butterfly factor that enables cross-subspace interaction:
\begin{equation}
x\sum_{i=1}^{r/2}(\mathbf{A}_i + \mathbf{A}_{i+r/2})(\mathbf{B}_i + \mathbf{B}_{i+r/2}) = x\mathbf{A}\begin{bmatrix}\mathbf{I} & \mathbf{I}\\\mathbf{I} & \mathbf{I}\end{bmatrix}\mathbf{B}.
\end{equation}
This formulation mixes information from $2r$ subspaces (compared to $r$ in vanilla LoRA), modeling richer interactions without introducing additional learnable weights.

\paragraph{Interpolation Parameter.}
The $\lambda$ hyperparameter controls the interpolation ratio between the two resulting subspace outputs during inference, allowing fine-grained control over the adaptation strength.

\paragraph{Configuration Schema.}
\begin{verbatim}
{
  "family": "LORA",
  "lambda": <float>  
  // mixing ratio between subspaces
  // (0.0 to 1.0)
}
\end{verbatim}

\subsection{Test-Time Scaling (TTS)}
\label{sec:tts_method}

Test-Time Scaling leverages multiple prompt batches to improve prediction stability through either routing or ensembling. This approach is particularly effective for tasks where multiple plausible interpretations compete.

\paragraph{Router Approach.}
Given a test question, TTS samples $m$ prompt batches from the test split and selects the batch whose representation is closest to the question. Two routing methods are supported:

\begin{itemize}
\item \textbf{M1 (avg\_sim\_score):} Compute similarity scores between each prompt in a batch and the test question, then average across the batch. Select the batch with highest average similarity.
\item \textbf{M2 (avg\_prompt\_embed):} Compute the mean prompt embedding for each batch, then select the batch whose mean embedding is closest to the test question embedding.
\end{itemize}

Euclidean distance was found to perform better empirically than cosine similarity for both methods.

\begin{figure}[h]
\centering
\includegraphics[width=0.9\linewidth]{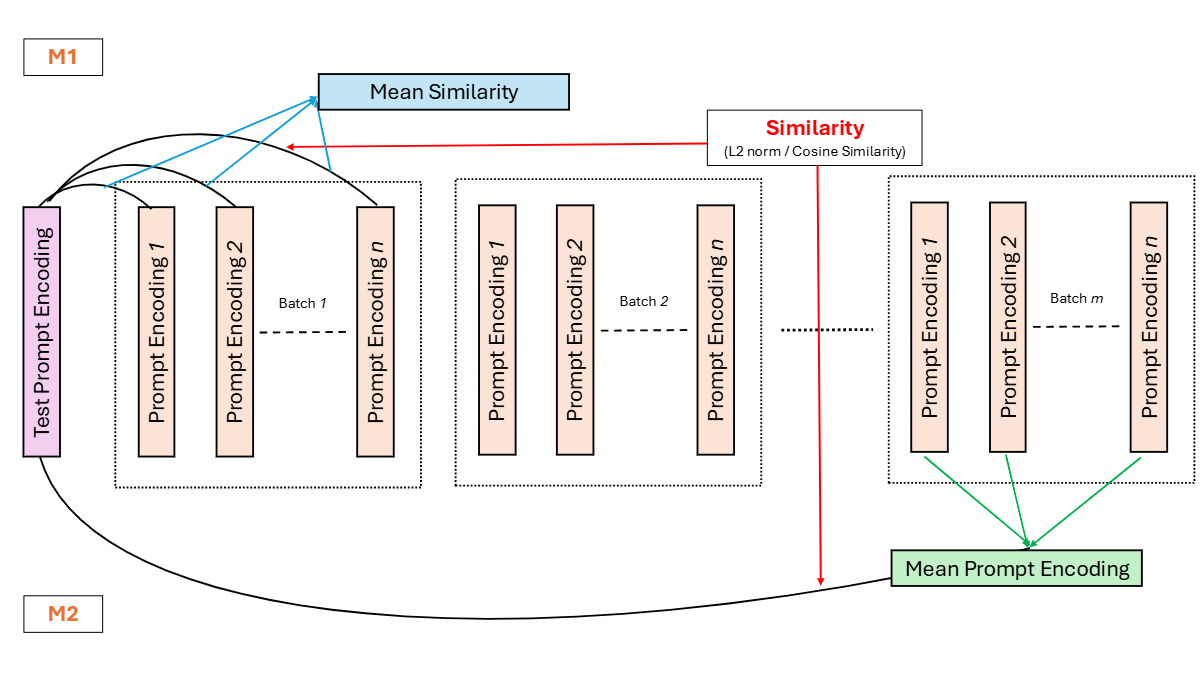}
\caption{\textbf{TTS Router Architecture.} M1 computes mean similarity scores between the test prompt encoding and individual prompt encodings within each batch. M2 computes similarity between the test encoding and mean prompt embeddings per batch.}
\label{fig:tts_router}
\end{figure}

\paragraph{Ensemble Approach.}
For tasks requiring aggregation across multiple adapter configurations:  \textbf{max\_confidence:} Select the prediction with highest confidence score across all configurations, \textbf{majority\_vote:} Aggregate predictions via voting across configurations and \textbf{sum\_logprobs:} Sum log-probabilities across configurations for each candidate answer.

\paragraph{Configuration Schema.}
\begin{verbatim}
{
  "family": "TTS",
  "num_prompt_batches": <integer>, 
  // batches sampled from test split
  "method": "<avg_sim_score |
  avg_prompt_embed |
  max_confidence | 
  majority_vote | 
  sum_logprobs>"
}
\end{verbatim}

\subsection{Latent Space Modification}
\label{sec:latent_method}

We introduce a lightweight, per-sample parameter applied to the final hidden layer, enabling rapid adaptation without modifying backbone parameters.

\paragraph{Problem Setting.}
Let $\mathcal{M}$ be a pretrained autoregressive LM with fixed parameters $\theta$. Given input prompt $x=(x_1,\dots,x_n)$, the model produces final hidden features $H=\mathcal{M}_{\mathrm{pre\text{-}LM}}(x)\in\mathbb{R}^{n\times d}$ before the LM head. Next-token probabilities are $p(y\mid x)=\mathrm{softmax}(W_{\mathrm{LM}}H)$.

\paragraph{Sample-Specific Parameter.}
SLOT introduces a per-sample additive parameter $\delta\in\mathbb{R}^{1\times d}$, broadcast across sequence positions:
\begin{equation}
H' = H + \delta, \qquad \mathrm{logits} = W_{\mathrm{LM}}(H+\delta).
\end{equation}

\paragraph{Prompt-Stage Optimization.}
Initialize $\delta^{(0)}=\mathbf{0}$ and optimize for $T$ steps by minimizing the negative log-likelihood of the prompt sequence:
\begin{equation}
\mathcal{L}(\delta) = -\sum_{i=1}^{n-1}\log p(x_{i+1}\mid x_{1:i},\delta).
\end{equation}
Since $\delta$ is applied only to the final hidden layer, features $H$ can be cached; each optimization step requires only forward/backward through the linear head $W_{\mathrm{LM}}$, yielding negligible overhead.

\paragraph{Generation Stage.}
During autoregressive decoding, SLOT reuses $\delta_{\mathrm{opt}}$ without further optimization:
\begin{equation}
x_{\mathrm{next}} \sim \mathrm{softmax}\big(W_{\mathrm{LM}}(H_{\mathrm{last}}+\delta_{\mathrm{opt}})\big).
\end{equation}

\paragraph{Computational Cost.}
Prompt-stage adaptation optimizes only $d$ parameters with per-step cost $O(d|V|)$ and generation-time overhead $O(d)$ per token.

\paragraph{Configuration Schema.}
\begin{verbatim}
{
  "family": "Latent",
  "slot_steps": <integer>,  
  // optimization steps (T)
  "slot_lr": <float>        
  // learning rate (eta)
}
\end{verbatim}

\begin{algorithm}[t]
\caption{SLOT: Sample-Specific LM Optimization at Test-Time}
\label{alg:slot_unified}
\begin{algorithmic}[1]
\STATE \textbf{Input:} pretrained LM $\mathcal{M}(\theta)$, prompt $x$, steps $T$, lr $\eta$
\STATE Initialize $\delta\leftarrow 0\in\mathbb{R}^{1\times d}$
\FOR{$t=0$ to $T-1$}
    \STATE $H\leftarrow \mathcal{M}_{\mathrm{pre\text{-}LM}}(x)$ \quad (can be cached)
    \STATE $\mathcal{L}(\delta)\leftarrow -\sum_{i=1}^{n-1}\log p(x_{i+1}\mid x_{1:i},\delta)$
    \STATE $\delta\leftarrow \mathrm{OptimizerStep}(\delta,\nabla_{\delta}\mathcal{L};\eta)$
\ENDFOR
\STATE \textbf{Decode:} generate with logits $W_{\mathrm{LM}}(H_{\mathrm{last}}+\delta)$
\STATE \textbf{Return:} generated continuation $y$
\end{algorithmic}
\end{algorithm}

\subsection{Strategy Selection via Reinforcement Learning}
\label{sec:strategy_selection}

The refinement policy $\pi_\phi$ selects strategies through a language-model-driven generation procedure. Given task context and few-shot exemplars, the strategy model emits structured JSON outputs specifying both the selected family and its configuration. This ensures refinement policies remain interpretable and directly executable.

\paragraph{Objective Formulation.}
\noindent We first formulate the objective for outer-loop RL training which generates adaptation strategies $\alpha$.
Let $\theta$ denote the parameters of the language model $\texttt{LM}_\theta$. In order to adapt to an unseen dataset (task) $\mathcal{D}$, FOCAL requires as specified in Section \ref{sec:methodology}, $\tau$ which is a context containing information relevant to the task and $\mathcal{E}$ which is the evaluation strategy and metric used to assess the model's downstream adaptation. Based on $\tau$, FOCAL generates an $\alpha$ and updates its parameters accordingly $\theta' \leftarrow \texttt{Update}(\theta, \alpha)$. We thus have an RL setup i.e., the model takes an \textit{action} (generating $\alpha$), receives a \textit{reward} $r$ based on $\texttt{LM}_{\theta'}$'s performance on $\mathcal{E}$ and updates its policy to maximize expected reward,
\vspace{-1pt}
\begin{equation*}
\label{eqn:objective}
\mathcal{L}_{\text{RL}}(\theta_t) :=\, 
 -\mathbb{E}_{(\tau, \mathcal{E}) \sim \mathcal{D}} \left[ 
    \mathbb{E}_{\alpha \sim \text{LM}_{\theta_t}(\cdot \mid \tau)} 
    \left[ r(\alpha, \mathcal{E}, \theta_t) \right] 
\right]
\end{equation*}

\noindent It is to be noted that the reward assigned to a given action depends on the model parameters $\theta$ at the time the action is taken (since $\theta$ is updated to $\theta'$, which is then evaluated). An implication of this is that the while modeling the RL state, one must therefore include $\theta$ in the policy's parameters as well along with $\tau$, even though the policy's observation is limited to $\tau$ (because it is extremely infeasible to directly place $\theta$ in the LLM's context window). Therefore, the (state, action, reward) triples which have been collected by using an older model weights, $\theta_{\text{old}}$, will not be aligned for the current model $\theta_{\text{current}}$. Hence, an on-policy approach should be adapted, by which adaptation strategies are sampled from and, even more importantly, the rewards itself will be calculated using the current model.

\vspace{0.5cm}
\noindent In particular, the specific on-policy approach used is ReST$^\text{\textit{EM}}$ \cite{singh2024humandatascalingselftraining} where samples are first generated from the current model and are filtered by using binary feedback [$r(\alpha, \mathcal{E}, \theta_t)$ is 1 if on $\mathcal{E}$, $\alpha$ improves $\text{LM}_{\theta_t}\text{'s performance}$ and is 0 otherwise]. The model is then fine-tuned on these samples and this continues in an iterative manner. Currently, only a deterministic number of samples are being generated, 20 to be precise. This could however be improvised to be dynamic in future version of the work wherein samples would continue to be generated until a particular confidence threshold, as determined by the model itself is reached instead. The same is true for number of iterations as well which is just 2 for now. The generation process employs a temperature of 1.0, nucleus sampling (\texttt{top-p = 0.9}) and top-k filtering (\texttt{top-k = 50}).

\paragraph{Dataset-Specific Configurations.}
Empirically discovered configurations exhibit intuitive alignment with task demands:

\begin{itemize}
\item \textbf{ARC-e, JAMA Clinical, PIQA $\rightarrow$ TTL:} Domain-specific or jargon-dense tasks benefit from token-level distribution correction via perplexity minimization. Example Configuration: \texttt{\{ttl\_steps: 25, learning\_rate: 1e-5, batch\_size: 4\}}.

\item \textbf{ARC-c, SocialIQA $\rightarrow$ Latent:} Abstract reasoning and social inference tasks require adjustment of hidden-state trajectories. Example Configuration: \texttt{\{slot\_steps: 5, slot\_lr: 0.1\}}.

\item \textbf{BoolQ, GSM-MC, MATH-MC $\rightarrow$ LoRA:} Structured reasoning tasks benefit from subspace mixing. Example Configuration: \texttt{\{lambda: 0.5\}}.

\item \textbf{HellaSwag, DivLogicEval, CodeMMLU $\rightarrow$ TTS:} Adversarial or multi-interpretation tasks benefit from ensemble-style aggregation. Example Configuration: \texttt{\{num\_prompt\_batches: 20, method: max\_confidence\}}.
\end{itemize}

\subsection{JSON Schemas and Prompting Template for Strategy Generation}
\label{sec:appendix_prompt}

For reproducibility, we provide the exact prompting template used to generate adaptation strategies. The model is instructed to output a single valid JSON object corresponding to one strategy family, with no additional text. Task context's are obtained using by prompting a foundational model with the few-shot examples of the unseen task analogous to \cite{charakorn2025texttolorainstanttransformeradaption}. 

\vspace{0.5em}
\noindent
\textbf{System Prompt.}

\begin{PromptBlock}
You are an expert AI agent tasked with generating an optimal adaptation strategy for a Large Language Model to improve its performance on a new, unseen task. Your goal is to output a single, structured JSON object that specifies the most promising strategy.
\end{PromptBlock}

\vspace{0.5em}
\noindent
\textbf{User Prompt.}

\begin{PromptBlock}
<Task Context>

Your Instruction:
Based on the task context and method descriptions below, generate a single JSON
object representing the most effective adaptation strategy. You must choose one
strategy family and output strictly valid JSON with no extra text.

JSON Output Format \& Strategy Families:

(1) Test-Time Training (TTT)
{
  "family": "TTT",
  "ttl_steps": <integer>,
  "learning_rate": <float>,
  "batch_size": <integer>,
  "shuffle_data": <boolean>
}

(2) LoRA Modification (LORA)
{
  "family": "LORA",
  "lambda": <float>
}

(3) Test-Time Scaling (TTS)
{
  "family": "TTS",
  "num_prompt_batches": <integer>,
  "method": "<avg_sim_score | avg_prompt_embed | max_confidence | majority_vote | sum_logprobs>"
}

(4) Latent Space Modification (Latent)
{
  "family": "Latent",
  "slot_steps": <integer>,
  "slot_lr": <float>
}

Now, provide only the JSON object for the <task> dataset.
\end{PromptBlock}

\vspace{0.5em}
\noindent
\textbf{Task Contexts}\\
\textit{Generation Prompt}: This prompt is used for querying \texttt{GPT-4o mini} to obtain the task descriptions for datasets
\begin{PromptBlock}
You are given a small set of example question-answer pairs from an unknown dataset. Your task is to infer the
underlying task definition and write a concise, professional task description suitable for inclusion in a machine
learning benchmark paper.

Instructions:
1. Do not mention specific example questions or answers.
2. Infer the core objective, skills being evaluated and
type of reasoning required.
3. Describe what the model is expected to do and what
competencies are being tested.
4. Write in neutral, academic language.

Output a single self-contained task description paragraph.

Examples from the dataset are provided below:
<question-answer examples>

Output only the task description. Do not include analysis, bullet points, or headings.
\end{PromptBlock}
Hereby, are the example task contexts used in this work, 
\textbf{(a) ARC-c}
\begin{PromptBlock}
This task is about analyzing questions which examine your grasp of scientific ideas. You must connect conceptual knowledge with practical examples from geology, ecology and environmental changes. The objective here is to evaluate various scientific scenarios and infer the most logical explanations or definitions based on established knowledge. This task will strengthen your analytical and reasoning skills in the context of natural science. Your role is to interpret questions focusing on earth science and biological interactions. This demands a clear understanding of relevant processes, such as decomposition, weathering and species adaptation.
\end{PromptBlock}

\textbf{(b) ARC-e}

\begin{PromptBlock}
Your job is to discern which information best answers a posed question, focusing on practical examples and scientific principles. This requires a strong grasp of underlying concepts in ecology or physics. You will analyze questions that explore important connections such as environmental issues or animal adaptations. Utilize your background knowledge to evaluate and select the most fitting answer. This task involves selecting answers that reflect accurate relationships or effects seen in nature or society. You will need to sort through potential choices critically to find the appropriate one.
\end{PromptBlock}

\textbf{(c) HellaSwag}
\begin{PromptBlock}
This task revolves around completing an unfinished text by selecting an ending that matches its tone and context. It requires you to think critically about how narratives develop and conclude effectively. This task asks you to select a suitable conclusion for an unfinished narrative or instructional content. It tests your comprehension and reasoning skills as you assess how well each option aligns with the given text. Your task involves completing an incomplete passage by selecting the ending that logically continues the context provided. This requires reading comprehension and the ability to infer meaning from a text. 
\end{PromptBlock}

\textbf{(d) PIQA}
\begin{PromptBlock}
You will explore practical questions and select an answer that presents a logical and widely accepted approach to solve a given problem or complete a task successfully. Analyze the provided scenarios where practical advice or solutions are required, focusing on selecting the most. commonly used or convenient method. Given a question related to common tasks, your responsibility is to discern which proposed solution aligns with typical practices or makes the task easier to achieve.
\end{PromptBlock}

\textbf{(e) WinoGrande}
\begin{PromptBlock}
In this exercise, you need to read short narratives and discern which person or object fits best within the context of the sentence.This task requires synthesizing information from concise textual scenarios to identify crucial elements that drive the narrative forward. The goal is to evaluate descriptions and select the entity that best aligns with the sentiments or actions presented in the scenario.
\end{PromptBlock}

\textbf{(f) BoolQ}
\begin{PromptBlock}
Analyze the given details about various subjects, including movies, sports and television shows. Your role is to confirm whether certain claims are true or false. Your task is to determine the truthfulness of specific statements based on the provided background information. This requires careful reading and comprehension of the content. The goal is to evaluate factual claims made in relation to highlighted texts. You will need to discern whether the statements align with the information provided.
\end{PromptBlock}

\textbf{(g) GSM-8K}
\begin{PromptBlock}
You will be tasked with interpreting mathematical situations described in words. The goal is to use logical 
reasoning and calculations to determine the numerical answers based on the context provided. This task challenges your problem-solving abilities through mathematical reasoning. You must carefully read each scenario and systematically work through the data to compute the final outcome. Your role is to engage with practical math scenarios presented as questions. The task requires translating textual data into numerical operations that will lead you to the final solution.
\end{PromptBlock}

\textbf{(h) MATH}
\begin{PromptBlock}
This task focuses on solving challenging mathematical problems that require multi-step logical reasoning rather than direct formula application. You will analyze competition-level mathematics questions spanning topics such as algebra, geometry, number theory, probability and calculus. The objective is to carefully interpret each problem, identify appropriate problem-solving strategies and carry out precise symbolic or numerical reasoning to arrive at a correct final answer. This task emphasizes structured thinking, the use of mathematical heuristics and the ability to connect multiple concepts within a single solution. Your role is to reason through complex scenarios, perform intermediate derivations when necessary and produce an exact answer that adheres to standard mathematical conventions. The task evaluates deep mathematical understanding and disciplined reasoning rather than surface-level computation or pattern matching.
\end{PromptBlock}

\textbf{(i) DivLogicEval}
\begin{PromptBlock}
This task focuses on evaluating your ability to perform precise logical reasoning over natural language statements. You will be given a set of premises written in fluent but often counterintuitive language, where commonsense intuition alone may be misleading. Your objective is to analyze the logical structure underlying these statements and determine which option is logically entailed, not entailed, or required as a missing assumption. The task demands careful attention to implications, negations and dependencies between statements rather than surface-level meaning. You must rely on formal reasoning principles to assess whether conclusions follow from the premises. This task is designed to isolate logical reasoning skills by minimizing reliance on background knowledge or real-world plausibility.
\end{PromptBlock}

\textbf{(j) SocialIQA}
\begin{PromptBlock}
This task focuses on reasoning about everyday social situations that involve human interactions, intentions and emotional responses. You are given a short context describing a social scenario, followed by a question that probes implicit social commonsense. Your objective is to select the most plausible answer from multiple choices based on how people typically think, feel, or act in such situations. The questions require you to infer motivations, emotional reactions, social norms, or likely actions before or after an event. This task evaluates your ability to reason about social dynamics, perspective-taking and cause-effect relationships in human behavior. Successfully completing this task demands an understanding of common social expectations and the ability to apply Theory of Mind reasoning to interpret the mental states of individuals involved.
\end{PromptBlock}

\textbf{(k) CodeMMLU}
\begin{PromptBlock}
This task focuses on evaluating your understanding of programming concepts, code semantics and software reasoning across a wide range of difficulty levels. You will analyze questions that involve reading, interpreting and reasoning about code snippets written in common programming languages. The objective is to assess your ability to understand control flow, data structures, algorithms and language-specific behaviors. This task requires careful examination of program logic, identification of errors or expected outputs and selection of the most appropriate answer based on correct computational reasoning. Your role is to apply foundational and advanced coding knowledge to infer how programs execute and how modifications affect their behavior. The task emphasizes precise reasoning about syntax, semantics and program execution rather than surface-level pattern matching.
\end{PromptBlock}

\textbf{(l) JAMA Clinical}
\begin{PromptBlock}
This task focuses on answering and explaining complex real-world clinical cases drawn from challenging medical scenarios. You are required to analyze detailed patient case descriptions that may include atypical presentations, incomplete information, or competing diagnoses. The objective is to apply clinical reasoning to identify the most appropriate diagnosis or next management step from multiple answer choices. Beyond selecting the correct option, this task emphasizes understanding why that choice is correct and why alternative options are less appropriate. Successfully completing this task requires synthesizing medical knowledge across domains, interpreting clinical findings and reasoning in a manner consistent with expert decision-making in real clinical settings. The task evaluates both diagnostic accuracy and the ability to justify medical decisions using coherent, medically sound explanations.
\end{PromptBlock}

\section{Baseline Hyper-parameters}
\label{sec:baseline_hyperparams}
For fair comparison, all baseline methods use the same LoRA configuration (rank $r=8$ for 0.5B and $r=16$ for 1.5B), training datasets and hardware setup as FOCAL. This section documents the specific hyperparameters used for each baseline method.

\paragraph{MAML-en-LLM:}
Following the implementation in \cite{sinha2024maml}, we use LoRA adapters with rank $r=8$ for the 0.5B model and $r=16$ for the 1.5B model, with LoRA alpha $\alpha=16$ and scaling factor $\alpha/r$ applied to weight updates. LoRA adapters are applied to the Q, V and O projections in attention layers. The method uses a MAML-2-1 configuration with $n=1$ task per step and $k=1$ adaptation step per task, trained with batch size 1 as specified in the original paper. Both inner and outer learning rates are set to $1 \times 10^{-5}$ and training proceeds for 10 epochs with a maximum of 50,000 steps. The optimizer is a shared AdamW with $\beta_1=0.9$, $\beta_2=0.999$, $\epsilon=10^{-8}$ and weight decay 0.01, where first and second moment estimates are shared between inner and outer optimizers. Gradient clipping is applied with maximum norm 1.0 and test-time adaptation uses 10 gradient steps on 25 support samples.

\paragraph{ABMLL:}
Following the implementation in \cite{zhang2025amortizedbayesianmetalearninglowrank}, we use LoRA rank $r=8$ for both model sizes, with adapters applied to Q, K, V and O projections in attention layers. Each LoRA layer maintains four adapters representing mean and variance for both global $\theta$ and task-specific $\phi$ parameters: $B_{\mu_\theta}$, $A_{\mu_\theta}$, $B_{\sigma_\theta}$, $A_{\sigma_\theta}$, $B_{\mu_\phi}$, $A_{\mu_\phi}$, $B_{\sigma_\phi}$ and $A_{\sigma_\phi}$, all initialized with scale 0.01. The method uses beta $\beta = 5 \times 10^{-7}$ to control $\mathrm{KL}(q(\phi|D) \| p(\phi|\theta))$ regularization, gamma $\gamma = 2 \times 10^{-20}$ to control $\mathrm{KL}(q(\theta) \| p(\theta))$ prior regularization, numerical stability constant $c = 1 \times 10^{-20}$ and sigma stabilizer $1 \times 10^{-6}$ added to softplus outputs. The Gamma prior on precision uses hyperparameters $a_0=1.0$ and $b_0=0.01$. Training uses inner and outer learning rates of $1 \times 10^{-5}$, with 5 inner loop steps for task-specific adaptation and 5 outer loop batches for meta-gradient computation. The batch size is 2 for distributed training (with per-device theoretical limit of 16) and training proceeds for 10 epochs. The outer loop optimizer is AdamW with default parameters for global $\theta$ parameters, while the inner loop uses SGD with learning rate $1 \times 10^{-5}$ for task-specific $\phi$ parameters. After each outer loop update, $\phi$ parameters are reset to match $\theta$ parameters. Gradient clipping with maximum norm 1.0 is applied and test-time adaptation uses 10 gradient steps on 25 support samples.


\begin{table}[!t]
\centering
\small
\renewcommand{\arraystretch}{1.05}
\setlength{\tabcolsep}{3pt}
\begin{tabular}{@{}ll@{}}
\toprule
\textbf{Symbol} & \textbf{Description} \\
\midrule
\rowcolor{lightblue}
\multicolumn{2}{l}{\textbf{Spaces, Tasks \& Distributions}} \\
$\mathcal{X}, \mathcal{Y}$ & Input and output spaces \\
$\mathcal{T}, \mathcal{T}_*$ & Task; target (unseen) task \\
$p(\mathcal{T}), p_{\mathcal{T}}(x,y)$ & Task distribution; task data distribution \\
$\mathcal{D}_{\mathcal{T}}$ & Dataset for task $\mathcal{T}$ \\
$\mathbb{R}, \mathbb{R}_+, \mathbb{E}$ & Reals; non-negative reals; expectation \\
\midrule
\rowcolor{lightblue}
\multicolumn{2}{l}{\textbf{Model \& Adapter Parameters}} \\
$\theta_0, \theta, \theta^*$ & Frozen pretrained; general; optimal params \\
$\theta^a \in \mathbb{R}^D$ & LoRA adapter parameter vector \\
$\theta^a_{\text{gen}}, \theta^a_{\text{aligned}}, \theta^a_*$ & Generated; aligned; refined adapters \\
$\Delta\theta, \tilde{\theta}$ & Parameter update; adapted params \\
\midrule
\rowcolor{lightblue}
\multicolumn{2}{l}{\textbf{LoRA Parameterization}} \\
$W = W_0 + BA^\top$ & Weight matrix with LoRA adaptation \\
$A \in \mathbb{R}^{r \times d_{\text{in}}}, B \in \mathbb{R}^{d_{\text{out}} \times r}$ & LoRA down/up projection matrices \\
$r$ & LoRA rank ($r=8$ for 0.5B; $r=16$ for 1.5B) \\
$\alpha, \Delta W = \frac{\alpha}{r}BA$ & Scaling factor; effective weight update \\
\midrule
\rowcolor{lightblue}
\multicolumn{2}{l}{\textbf{Stage 1: Foundation Consolidation}} \\
$\mathcal{G}_\phi, \phi, \phi^*$ & Hyper-conv generator; params; optimal \\
$\mathbf{C} \in \mathbb{R}^{B \times N \times L \times C}$ & Prompt conditioning tensor \\
$B, N, L, C$ & Batch size; \#prompts; seq length; embed dim \\
$k, I, K[i], k_i^j, e_i^j$ & Token size; \#layers; tokens; positional embed \\
\midrule
\rowcolor{lightblue}
\multicolumn{2}{l}{\textbf{Stage 2: Knowledge-Task Alignment (VAE)}} \\
$\mathbf{v}_{\mathcal{T}_*} = \mathbf{z}^{\text{ft}} - \mathbf{z}^{(0)}$ & Task vector (fine-tuned $-$ pretrained repr.) \\
$q_\phi(\mathbf{z} \mid \cdot), \text{Dec}_\psi$ & VAE encoder posterior; decoder \\
$\mu_\phi, \sigma_\phi^2, \mathbf{z}, \psi$ & Posterior mean/variance; latent; decoder params \\
$\mathcal{L}_{\text{align}}, \mathcal{L}_{\text{recon}}, \mathcal{L}_{\text{KL}}$ & Alignment; reconstruction; KL losses \\
$\lambda_{\text{KL}}, \text{KL}(\cdot \| \cdot)$ & KL weight (0-0.005); KL divergence \\
$\mathcal{N}(\mu, \sigma^2)$ & Normal distribution \\
\midrule
\rowcolor{lightblue}
\multicolumn{2}{l}{\textbf{Stage 3: Task-Specific Refinement}} \\
$\mathcal{A} = \{\texttt{TTL}, \texttt{LoRA}, \texttt{TTS}, \texttt{Latent}\}$ & Adaptation strategy set \\
$\alpha \in \mathcal{A}, \alpha^*$ & Strategy; optimal strategy \\
$\pi_\phi, \tau, R(\tau, \alpha)$ & Refinement policy; task context; reward \\
$\mathcal{L}_{\text{RL}}, \mathcal{E}$ & RL objective; evaluation metric \\
\midrule
\rowcolor{lightblue}
\multicolumn{2}{l}{\textbf{TTL \& Latent Space Modification}} \\
$\mathcal{P}(x; \theta), \mathcal{P}_0$ & Perplexity; threshold \\
$S(x), \lambda, T, M$ & Selection weight; scaling; seq len; \#samples \\
$H, H', \delta, \delta_{\text{opt}}$ & Hidden features; modified; additive param \\
$W_{\text{LM}}, |V|, d, n$ & LM head; vocab size; hidden dim; seq len \\
\midrule
\rowcolor{lightblue}
\multicolumn{2}{l}{\textbf{Two-Subspace Mixing LoRA}} \\
$\mathbf{A}_i, \mathbf{B}_i$ & Rank-1 LoRA components \\
$\mathbf{I}_{r \times r}, \lambda$ & Identity mixer; interpolation param (0-1) \\
\midrule
\rowcolor{lightblue}
\multicolumn{2}{l}{\textbf{Loss Functions \& Analysis}} \\
$\ell, \mathcal{L}_{\mathcal{T}}, \eta$ & Task loss; task-specific loss; learning rate \\
$\cos(g_i, g_j), \mathbf{g}_{\mathcal{T}}$ & Gradient cosine similarity; gradient vector \\
$\|W\|_1, \|W\|_2$ & L1 and L2 norms \\
\midrule
\rowcolor{lightblue}
\multicolumn{2}{l}{\textbf{Key Hyperparameters}} \\
LR (Stage 1) & $10^{-4}$ (pretrain), $10^{-5}$ (fine-tune) \\
Steps, Batch & 75/50 steps; batch size 32 \\
VAE Training & 4000 epochs; LR $10^{-3}$/$10^{-4}$ \\
\bottomrule
\end{tabular}
\caption{Notation reference for mathematical symbols and hyperparameters.}
\label{tab:notation}
\end{table}

\section{Limitations and Future Work}
\label{sec:limitations}

While FOCAL demonstrates consistent improvements over bi-level meta-learning baselines across multiple benchmarks, several limitations warrant acknowledgment and promising directions for future research emerge from this work.

\paragraph{Model Scale and Architecture Coverage.}
Our experiments focus on Qwen2.5 models at 0.5B and 1.5B parameter scales. Validation on larger models (e.g., 7B, 13B, or 70B parameters) would strengthen claims regarding scalability and confirm whether the benefits of temporal separation persist at scales where models possess greater inherent capacity. Furthermore, extending evaluation to other LLM families beyond Qwen2.5-such as Llama \cite{touvron2023llamaopenefficientfoundation}, DeepSeek \cite{deepseekai2024deepseekllmscalingopensource}, or Mixtral \cite{jiang2024mixtralexperts}-would provide evidence for the generality of FOCAL's design principles across architectural variations and pretraining regimes.

\paragraph{Parameter-Efficient Fine-Tuning Method Generalization.}
FOCAL's current implementation relies exclusively on Low-Rank Adaptation (LoRA) as the parameter-efficient fine-tuning mechanism. Exploring how the temporal separation paradigm extends to alternative PEFT methods-such as prompt tuning \cite{lester2021powerscaleparameterefficientprompt}, prefix tuning \cite{li2021prefixtuningoptimizingcontinuousprompts} or adapter layers \cite{liu2022fewshotparameterefficientfinetuningbetter}-represents an important direction. Different PEFT methods impose distinct structural constraints on the adaptation process and understanding whether FOCAL's three-stage decomposition remains effective under these alternative parameterizations would clarify the scope of its applicability.

\paragraph{Evaluation on Multi-Turn and Interactive Settings.}
Our evaluation is limited to single-turn benchmarks, where tasks can be evaluated through isolated question-answering or generation tasks. Multi-turn dialogue, interactive reasoning and task-oriented conversation settings introduce temporal dependencies, context accumulation and dynamic adaptation requirements that are not captured in our current experimental design. Extending FOCAL to these settings would require investigating how foundation consolidation, alignment and refinement interact with conversation state and whether stage boundaries should be reconsidered in temporally extended interactions.

\paragraph{Identifying Task-Critical Parameters via Mechanistic Interpretability.}
Inspired by prior work in quantization, pruning and the lottery ticket hypothesis~\cite{tang2025lotteryllmhypothesisrethinking}, we observe that only a subset of parameters may be crucial for specific tasks. FOCAL currently updates low-rank parameters uniformly across all adapter layers. A promising future direction involves integrating principles from mechanistic interpretability to \textit{first identify task-critical parameter subsets} before applying updates. This could involve analyzing circuit-level activations, gradient saliency, or attention attribution to selectively target parameters that contribute most to task-specific reasoning. Such an approach could further increase adaptation efficiency and sparsity beyond the improvement already observed.

\paragraph{Unbounded Exploration of Full-Model Weight Modification.}
FOCAL operates within the constraint of frozen base model parameters, performing adaptation exclusively through LoRA adapters. A more challenging and open direction is enabling \textit{unbounded exploration of the hypothesis space for full-model weight modification}. This would involve relaxing the frozen-backbone assumption and developing principled methods for selective full-parameter updates that preserve foundation knowledge while enabling deeper specialization. Potential approaches include learned masking strategies, dynamic parameter allocation, or hierarchical adaptation policies that determine which layers and parameters should be modified based on task characteristics.

\paragraph{Continual and Sequential Adaptation.}
FOCAL's current formulation assumes a fixed training task distribution and one-time deployment to target tasks. Extending the framework to continual learning settings-where tasks arrive sequentially and the model must adapt without catastrophic forgetting-poses interesting challenges. Questions include: (1) how frequently should foundation consolidation be re-executed as task distributions shift? (2) can alignment and refinement stages be made incremental? and (3) what role does temporal separation play in mitigating interference between sequentially learned tasks?



\section{Notation and Symbols}
\label{sec:notation}

Table~\ref{tab:notation} provides a comprehensive reference for all mathematical notation used in this paper.

\section*{Checklist}
\label{sec:checklist}

The checklist follows the references. For each question, choose your answer from the three possible options: Yes, No, Not Applicable.  You are encouraged to include a justification to your answer, either by referencing the appropriate section of your paper or providing a brief inline description (1-2 sentences).
Please do not modify the questions.  Note that the Checklist section does not count towards the page limit. Not including the checklist in the first submission won't result in desk rejection, although in such case we will ask you to upload it during the author response period and include it in camera ready (if accepted).

\textbf{In your paper, please delete this instructions block and only keep the Checklist section heading above along with the questions/answers below.}

\begin{enumerate}

  \item For all models and algorithms presented, check if you include:
  \begin{enumerate}
    \item A clear description of the mathematical setting, assumptions, algorithm and/or model. [Yes/No/Not Applicable] \hfill{\textbf{\textcolor{red}{Yes}}}
    \item An analysis of the properties and complexity (time, space, sample size) of any algorithm. [Yes/No/Not Applicable] \hfill{\textbf{\textcolor{red}{Yes}}}
    \item (Optional) Anonymized source code, with specification of all dependencies, including external libraries. [Yes/No/Not Applicable] \hfill{\textbf{\textcolor{red}{No}}}
  \end{enumerate}

  \item For any theoretical claim, check if you include:
  \begin{enumerate}
    \item Statements of the full set of assumptions of all theoretical results. [Yes/No/Not Applicable] \hfill{\textbf{\textcolor{red}{NA}}}
    \item Complete proofs of all theoretical results. [Yes/No/Not Applicable] \hfill{\textbf{\textcolor{red}{NA}}}
    \item Clear explanations of any assumptions. [Yes/No/Not Applicable] \hfill{\textbf{\textcolor{red}{NA}}}
  \end{enumerate}

  \item For all figures and tables that present empirical results, check if you include:
  \begin{enumerate}
    \item The code, data and instructions needed to reproduce the main experimental results (either in the supplemental material or as a URL). [Yes/No/Not Applicable] \hfill{\textbf{\textcolor{red}{Yes}}}
    \item All the training details (e.g., data splits, hyperparameters, how they were chosen). [Yes/No/Not Applicable] \hfill{\textbf{\textcolor{red}{Yes}}}
    \item A clear definition of the specific measure or statistics and error bars (e.g., with respect to the random seed after running experiments multiple times). [Yes/No/Not Applicable] \hfill{\textbf{\textcolor{red}{No}}}
    \item A description of the computing infrastructure used. (e.g., type of GPUs, internal cluster, or cloud provider). [Yes/No/Not Applicable] \hfill{\textbf{\textcolor{red}{Yes}}}
  \end{enumerate}

  \item If you are using existing assets (e.g., code, data, models) or curating/releasing new assets, check if you include:
  \begin{enumerate}
    \item Citations of the creator If your work uses existing assets. [Yes/No/Not Applicable] \hfill{\textbf{\textcolor{red}{Yes}}}
    \item The license information of the assets, if applicable. [Yes/No/Not Applicable] \hfill{\textbf{\textcolor{red}{Yes}}}
    \item New assets either in the supplemental material or as a URL, if applicable. [Yes/No/Not Applicable] \hfill{\textbf{\textcolor{red}{NA}}}
    \item Information about consent from data providers/curators. [Yes/No/Not Applicable] \hfill{\textbf{\textcolor{red}{Yes}}}
    \item Discussion of sensible content if applicable, e.g., personally identifiable information or offensive content. [Yes/No/Not Applicable] \hfill{\textbf{\textcolor{red}{NA}}}
  \end{enumerate}

  \item If you used crowdsourcing or conducted research with human subjects, check if you include:
  \begin{enumerate}
    \item The full text of instructions given to participants and screenshots. [Yes/No/Not Applicable] \hfill{\textbf{\textcolor{red}{NA}}}
    \item Descriptions of potential participant risks, with links to Institutional Review Board (IRB) approvals if applicable. [Yes/No/Not Applicable] \hfill{\textbf{\textcolor{red}{NA}}}
    \item The estimated hourly wage paid to participants and the total amount spent on participant compensation. [Yes/No/Not Applicable] \hfill{\textbf{\textcolor{red}{NA}}}
  \end{enumerate}

\end{enumerate}

\clearpage
\appendix
\thispagestyle{empty}


\end{document}